\documentclass{infynai}

\usepackage{placeins}
\usepackage{xspace}
\newcommand{\modelname}{Kanon\xspace}
\newcommand{\benchname}{KanonBench\xspace}
\hypersetup{
  pdftitle={\modelname: Infrastructure-Level Recursive Self-Improvement for LLM Accelerator Kernels},
  pdfauthor={InfynAI {\modelname} Team}
}

\brandname{INFYNAI}
\shorttitle{\modelname: Recursive Self-Improvement for LLM Accelerator Kernels}
\date{December 2026}

\title{\modelname: Infrastructure-Level Recursive Self-Improvement for LLM Accelerator Kernels}
\author{\textbf{InfynAI {\modelname} Team}}
\affiliations{InfynAI Research}
\metadata{\infynmeta{\faGithub}{GitHub}{https://github.com/InfynAI-Research/KanonBench}}

\abstract{%
Vendor kernel libraries for emerging AI accelerators struggle to keep pace with evolving LLM architectures.
Across eight open-weight LLMs and VLMs on two Ascend NPU generations, 51\% to 61\% of device compute time falls outside linear projections and standard attention, led by irregular MoE gathers, batched small-matrix triangular solves, and short causal convolutions.
Tensor compilers and tile DSLs excel on regular dense algebra but lag on dynamic indexing, sequential solvers, and evolving NPU backends, while LLM agents tune isolated shapes against black-box latency through hours of single-chip trial and error that fail to transfer across NPU generations.
We present \textbf{\modelname}, a recursive self-improving kernel optimizer for Ascend NPUs.
\modelname combines interleaved compute-and-DMA profiling and AI Core pipeline counters with host-screened tree search to synthesize and tune native Ascend~C schedules, then distills verified strategies with hardware guards into a knowledge base shared across operators, generators, and chips.
We release \textbf{\benchname}, a 48-operator, 694-case benchmark from 17.5 billion production launches across two Ascend generations, with all 136 verified Ascend~C kernels.
\modelname outperforms stock CANN on all 136 tasks at \textbf{2.35$\boldsymbol{\times}$}, \textbf{2.39$\boldsymbol{\times}$}, and \textbf{1.56$\boldsymbol{\times}$} workload-weighted harmonic speedup on Ascend 910B2C, 910C, and 950PR.
Integrated into PyTorch, these kernels accelerate end-to-end inference by $1.31\times$ to $4.26\times$ (\textbf{2.22$\boldsymbol{\times}$} geometric mean across 14 configurations) and cut time to first token by up to $22.1\times$ and MoE decode time per output token by up to $4.13\times$.
}

\begin{document}
\maketitle
\suppressfloats[t]

\section{Introduction}
\label{sec:intro}

Vendor libraries such as cuBLAS, cuDNN~\citep{chetlur2014cudnn}, and CANN~\citep{liao2021ascend} optimize dense matrix multiplication (GEMM), while hand-tuned kernels in FlashAttention and FlashInfer~\citep{dao2022flashattention,dao2024flashattention2,shah2024flashattention3,ye2025flashinfer} accelerate standard self-attention.
However, across the open-weight LLMs and VLMs we profile, 51\% to 61\% of NPU compute time falls outside linear projections and self-attention.
These models use fine-grained mixture-of-experts (MoE)~\citep{jiang2024mixtral,deepseek2024v3}, Multi-head Latent Attention (MLA)~\citep{deepseek2024v2}, Gated DeltaNet (GDN)~\citep{yang2025gateddeltanet}, and Mamba state-space layers~\citep{gu2023mamba,dao2024mamba2}.
Much of the remaining compute time goes to irregular expert-weight gathers during MoE decode, batched small-matrix triangular solves during chunkwise GDN prefill, and short causal convolutions.

\begin{figure}[t]
  \centering
  \includegraphics[width=\textwidth]{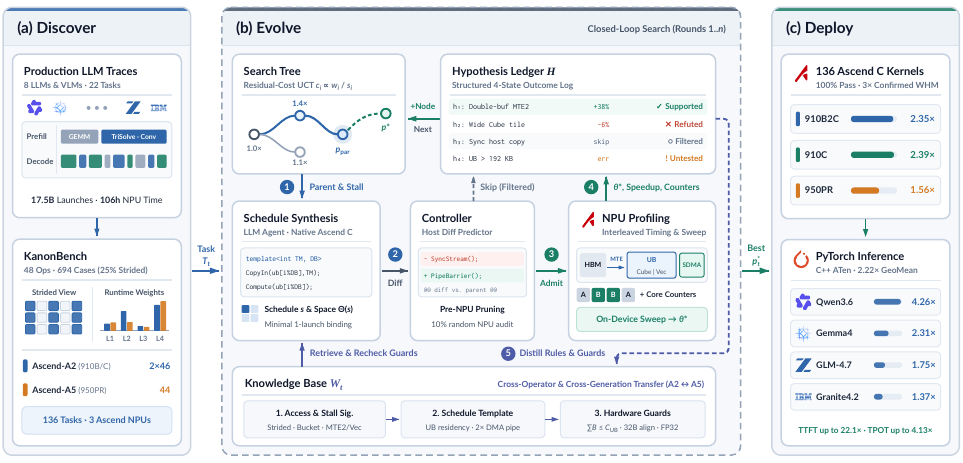}
  \caption{\caplead{Overview of \modelname.}
  (a) PyTorch-NPU traces from eight LLMs and VLMs supply 17.5 billion launches for \benchname, which covers 48 operators and 694 cases across Ascend-A2 and Ascend-A5.
  (b) \modelname uses pipeline stalls and previously verified scheduling rules to generate Ascend~C kernels. The Controller screens edits on the host before on-device verification and autotuning. Each search contributes new scheduling rules and hardware constraints to the knowledge base.
  (c) C++ ATen dispatch integrates 136 verified kernels across 910B2C, 910C, and 950PR into end-to-end PyTorch LLM inference.}
  \label{fig:overview}
\end{figure}

Tensor compilers such as TVM, Ansor, MetaSchedule, and Mirage and tile DSLs such as Triton~\citep{chen2018tvm,zheng2020ansor,tillet2019triton,shao2022metaschedule,wu2025mirage} automate regular dense tensor algebra, yet struggle with data-dependent indexing and sequential solvers while their codegen backends lag behind decoupled pipelines on new non-CUDA NPUs.
Recent LLM and reinforcement learning (RL) agents bypass compiler backends by synthesizing native kernel source directly against hardware verifiers through evolutionary search~\citep{mankowitz2023alphadev,romeraparedes2024funsearch,novikov2025alphaevolve,lange2025aicuda,guo2025evoengineer}, RL post-training~\citep{baronio2025kevin,li2025cudal1,liu2026drkernel,dai2026cudaagent,cao2026ascendkernelgen,wang2026ascendllm}, counter or compiler feedback~\citep{tschand2025swizzleperf,ye2026cake}, and exemplar retrieval~\citep{liao2025kernelevolve,qiu2026agenticcann,pan2026cannbotcake}.
Closing this synthesis-and-verification loop enables infrastructure-level recursive self-improvement (RSI), where each run accelerates deployed models and informs later searches.
Yet existing agents still optimize isolated microbenchmarks one operator and one chip at a time, leaving a wide gap to production deployment across NPU generations.

This gap begins with how current systems evaluate kernels.
Standard suites such as KernelBench~\citep{ouyang2025kernelbench}, TritonBench~\citep{li2025tritonbench}, and MultiKernelBench~\citep{wen2025multikernelbench} weight contiguous synthetic shapes equally, whereas even recent trace-based and multi-accelerator benchmarks~\citep{xing2026flashinferbench,oliaro2026fastkernels,yang2026atrex,gao2026cannbench,zhang2026ascendgym,si2026kernelrank} rarely preserve non-contiguous strided views alongside cross-generation shifts between compute-bound prefill and bandwidth-bound decode.
Even on representative inputs, sequential timing distorts microsecond kernels through cold device clocks, compute-only timers miss asynchronous System DMA transfers~\citep{lange2025robustkbench,woo2025tritonrl}, and scalar latency alone cannot distinguish stalls across the AI Core's \code{Cube}, \code{Vector}, \code{Scalar}, and \code{MTE2}/\code{MTE3} pipelines.

Without pipeline-level diagnosis, raw-source search relies on costly trial and error within each task and leaves little portable knowledge across targets.
Within a single operator, overwriting one source file risks losing a working fast path on other shape buckets, while benchmarking every compilable edit on hardware burns hours of exclusive NPU access on regressions already visible in the diff.
Even sound schedules suffer when boilerplate framework wrappers add microsecond launch overhead or hardcoded tile sizes overflow scratchpad memory.
Across operators and chips, moreover, evolutionary runs restart from scratch, RL post-training locks hardware priors inside a single generator's weights, and retrieved source code embeds chip-specific buffer and tile assumptions that break on the next NPU generation.

We present \textbf{\modelname}, a self-improving kernel optimization system for Ascend NPUs that connects production workload discovery to deployment in a closed loop (\Cref{fig:overview}).
To focus optimization on real inference bottlenecks, we distill PyTorch-NPU traces into \textbf{\benchname}, whose 48 compute operators and 694 cases preserve production tensor strides and empirical prefill and decode runtime weights across Ascend-A2 and Ascend-A5 (\Cref{sec:workload}).
During optimization (\Cref{sec:system}), a search tree uses these weights to target high-residual-cost paths, generating parameterized Ascend~C kernels and screening each compiled diff through a learned host-side Controller before reserving an NPU.
\modelname tunes admitted candidates on device and profiles compute and asynchronous DMA intervals alongside AI Core pipeline counters. A hypothesis ledger records the results to guide subsequent edits.
Verified schedules and their scratchpad, DMA alignment, and precision guards accumulate in a persistent knowledge base $\mathcal{W}_t$ keyed by access pattern and pipeline stall so later searches can retrieve proven strategies, recheck target guards, and adapt parameters across unseen operators, generator models, and NPU generations.

In contrast to systems tied to dense-algebra compiler backends, generator-specific RL weights, or raw code exemplars, \modelname uses interleaved compute-and-DMA measurements and pipeline counters both to steer search and to govern cross-chip transfer.
\modelname outperforms stock CANN on all 136 \benchname tasks, including every microsecond operator, and delivers $2.35\times$, $2.39\times$, and $1.56\times$ workload-weighted harmonic speedups on Ascend 910B2C, 910C, and 950PR, respectively (\Cref{sec:exp_main}).
Integrated into PyTorch, these kernels accelerate end-to-end LLM inference by $1.31\times$ to $4.26\times$ ($2.22\times$ geometric mean, \Cref{sec:exp_e2e}) and cut GDN prefill time to first token (TTFT) by up to $22.1\times$ and MoE decode time per output token (TPOT) by up to $4.13\times$.

We summarize our main contributions below.
\begin{itemize}
  \item \textbf{Multi-generation workload benchmark.} \textbf{\benchname} characterizes how inference bottlenecks shift across NPU generations while preserving production tensor strides and runtime weights.
  \item \textbf{Closed-loop self-improving kernel optimizer.} \textbf{\modelname} unifies interleaved profiling and stall attribution, Controller-gated tree search, native parameterized synthesis, and guarded cross-chip knowledge evolution.
  \item \textbf{Open-source Ascend~C kernels and PyTorch acceleration.} We release \textbf{\benchname} and all 136 verified Ascend~C kernels, accelerating end-to-end PyTorch LLM inference.
\end{itemize}

\section{\benchname}
\label{sec:workload}

Across two generations of Ascend NPUs, the same operators dominate production LLM inference, yet their shares of device compute time shift sharply.
We characterize these shifts in \Cref{sec:workload_char} and use the traces to preserve each generation's runtime weights and tensor strides in \textbf{\benchname}, described in \Cref{sec:benchmark_spec}.

\subsection{Multi-Generation Workload Characterization}
\label{sec:workload_char}

We profile the eight open-weight LLMs and VLMs in \Cref{tab:models_matrix} under PyTorch-NPU eager execution at native BF16/FP16 precision.
They span dense Transformers, GDN, MLA, sliding-window attention (SWA), Mamba state-space layers, and MoE.
Of 22 tasks, 10 BFCL~v4 subsets test tool use and 6 LongBench~v1 subsets test long-context retrieval.
We use AIME~2026 for math, GPQA-Diamond for science QA, IFBench for instruction following, and WildChat-1M for dialogue.
Omitting both multimodal reasoning tasks (MMMU-Pro and OmniDocBench~v1.6) for the four text-only models leaves 168 model--task pairs per platform.

\begin{table}[htbp]
  \centering
  \caption{\caplead{Profiled open-weight LLM and VLM architectures.} Across a 22-task evaluation suite, each architecture exposes distinct operator bottlenecks beyond dense linear projections.}
  \label{tab:models_matrix}
  \scriptsize\renewcommand{\arraystretch}{1.22}
  \setlength{\tabcolsep}{3.0pt}
  \begin{tabularx}{\textwidth}{llcc>{\raggedright\arraybackslash}X}
    \toprule
    \rowcolor{InfynTblHead}
    \tblboth\textbf{Model} & \textbf{Architecture Family} & \textbf{Vision} & \textbf{Tasks} & \textbf{Hotspots Beyond Dense Linear} \\
    \midrule
    \tbltop Qwen3.8-27B~\citep{qwen2026qwen38} & Hybrid Linear Attn.\ (GDN, Dense) & Yes & 22/22 & \code{linalg\_solve\_triangular}, \code{conv1d}, \code{npu\_rms\_norm} \\
    Qwen3.6-35B-A3B~\citep{qwen2026qwen36} & Hybrid Linear Attn.\ (GDN, MoE) & Yes & 22/22 & \code{index.Tensor}, \code{linalg\_solve\_triangular}, \code{\_grouped\_mm} \\
    GLM-4.7-Flash~\citep{zai2026glm47flash} & Multi-head Latent Attn.\ (MoE) & No & 20/22 & \code{index.Tensor}, \code{\_grouped\_mm}, \code{topk} \\
    Gemma4-31B-IT~\citep{gemma2026gemma4} & Dense Transformer (VLM) & Yes & 22/22 & \code{scaled\_\allowbreak dot\_\allowbreak product\_\allowbreak attention}, \code{cat}, \code{copy\_} \\
    Gemma4-26B-A4B~\citep{gemma2026gemma4} & Sliding-Window Attn.\ (MoE, VLM) & Yes & 22/22 & \code{scaled\_\allowbreak dot\_\allowbreak product\_\allowbreak attention}, \code{index.Tensor}, \code{topk} \\
    OLMo3.1-32B~\citep{olmo2025olmo3} & Dense Transformer & No & 20/22 & \code{scaled\_\allowbreak dot\_\allowbreak product\_\allowbreak attention}, \code{npu\_rms\_norm}, \code{silu} \\
    Granite4.2-30B~\citep{ibm2026granite42} & Dense Transformer (RoPE) & No & 20/22 & \code{scaled\_\allowbreak dot\_\allowbreak product\_\allowbreak attention}, \code{cat}, \code{npu\_rms\_norm} \\
    \tblbot Nemotron3.5-30B-A3B~\citep{nvidia2026nemotron35} & State-Space + MoE (Mamba) & No & 20/22 & \code{conv1d}, \code{index.Tensor}, \code{sum.dim\_IntList} \\
    \bottomrule
  \end{tabularx}
\end{table}

The traces span 106.0 device-hours and 17.5B kernel launches.
On Ascend 910B2C (Da~Vinci 910, A2 generation), 1,864 runs cover 84.05 device-hours and 11.76B launches, while 991 runs on Ascend 950PR (dav-3510, A5 generation) add 21.97 device-hours and 5.76B launches.
After we exclude zero-copy metadata views and host--device transfers, the top 46 operators on 910B2C and top 44 on 950PR account for $99.68\%$ and $99.58\%$ of device compute time, respectively.
To compare models and generations, we classify the 48 operators in the union by function as \textbf{L1} (\emph{Elementwise \& Casts}), \textbf{L2} (\emph{Layout, Copy \& Indexing}), \textbf{L3} (\emph{Reduction, Norm \& Selection}), and \textbf{L4} (\emph{Matrix, Conv \& Solvers}).

\paragraph{Bottlenecks Beyond Dense GEMM and Attention.}
The top 12 operators by 910B2C compute time in \Cref{tab:top12_hotspots} account for over $93\%$ of device compute time on both generations.
Yet operations outside \code{aten.linear.default} and \code{aten.scaled\_dot\_product\_attention.default} consume $61.00\%$ of device compute time on 910B2C and $50.97\%$ on 950PR.
Autoregressive decode accounts for $83.7\%$ and $71.3\%$ of compute time, respectively, and \code{linear} on 910B2C spends $97.2\%$ of its time in decode on narrow matrix-vector products limited by HBM bandwidth.
On 910B2C, the decode share reaches $99.9\%$ for \code{aten.index.Tensor}, which gathers expert weights irregularly in MoE layers, and $99.3\%$ for \code{aten.conv1d.default}, which applies short causal depthwise 1D convolutions in Mamba and GDN.
GDN batches $64 \times 64$ unit lower-triangular solves in 5D tensors during chunkwise prefill~\citep{yang2025gateddeltanet}, when \code{aten.linalg\_solve\_triangular.default} takes a median of $392.4$~ms across cases on 910B2C and $357.2$~ms on 950PR.
Strided views complicate layout-sensitive operations such as \code{copy\_}, \code{cat}, and \code{\_grouped\_mm}.
Data-dependent gathers, sequential triangular substitution, and bimodal prefill and decode layouts fall outside regular dense-algebra auto-schedulers and outpace high-level DSL backends on new NPU pipelines.
\modelname therefore synthesizes native Ascend~C schedules directly (\Cref{sec:method_synthesis}) to coordinate scratchpad residency and asynchronous DMA across these four patterns.

\begin{table}[htbp]
  \centering
  \caption{\caplead{Top 12 compute operators across Ascend generations.} Operators are ranked by device compute-time share on 910B2C (A2). Totals and $\Delta$ (A2 to 950PR in percentage points) are computed from unrounded shares. Kernel calls, decode time share, and distinct shapes refer to 910B2C; case medians across selected benchmark cases are listed in A2 / A5 order.}
  \label{tab:top12_hotspots}
  \scriptsize\renewcommand{\arraystretch}{1.22}\setlength{\tabcolsep}{2.8pt}
  \begin{tabularx}{\textwidth}{r>{\raggedright\arraybackslash}Xcrrrrrrr}
    \toprule
    \rowcolor{InfynTblHead}
    \tbltop\textbf{\#} & \textbf{Compute Operator} & \textbf{Cat.} & \textbf{A2} & \textbf{A5} & \textbf{$\Delta$} & \textbf{A2} & \textbf{A2} & \textbf{Distinct} & \textbf{Case Median} \\
    \rowcolor{InfynTblHead}
    \tblbot & & & \textbf{Share} & \textbf{Share} & \textbf{(pp)} & \textbf{Calls} & \textbf{Decode} & \textbf{Shapes} & \textbf{(A2 / A5)} \\
    \midrule
    \tbltop 1 & \code{aten.linear.default} & L4 & 32.38\% & 42.41\% & $+$10.03 & 1.22B & 97.2\% & 53,972 & 250 / 173\,$\mu$s \\
    2 & \code{aten.index.Tensor} & L2 & 25.36\% & 4.90\% & $-$20.47 & 131.5M & 99.9\% & 7,208 & 807 / 74.5\,$\mu$s \\
    3 & \code{aten.linalg\_\allowbreak solve\_\allowbreak triangular.default} & L4 & 14.03\% & 25.51\% & $+$11.49 & 0.1M & 0.0\% & 361 & 392.4 / 357.2\,ms \\
    4 & \code{aten.scaled\_\allowbreak dot\_\allowbreak product\_\allowbreak attention.default} & L4 & 6.62\% & 6.63\% & $+$0.01 & 102.1M & 95.7\% & 174,569 & 480 / 282\,$\mu$s \\
    5 & \code{aten.conv1d.default} & L4 & 4.78\% & 0.45\% & $-$4.32 & 57.1M & 99.3\% & 1,620 & 286 / 13.1\,$\mu$s \\
    6 & \code{aten.mul.Tensor} & L1 & 3.84\% & 3.91\% & $+$0.07 & 2.36B & 94.8\% & 65,993 & 11.2 / 2.38\,$\mu$s \\
    7 & \code{aten.copy\_.default} & L2 & 2.00\% & 2.62\% & $+$0.62 & 203.6M & 98.7\% & 46,139 & 51.7 / 38.6\,$\mu$s \\
    8 & \code{aten.cat.default} & L2 & 1.80\% & 2.58\% & $+$0.78 & 517.7M & 98.3\% & 316,862 & 21.6 / 13.4\,$\mu$s \\
    9 & \code{aten.bmm.default} & L4 & 1.03\% & 1.70\% & $+$0.68 & 140.8M & 100.0\% & 9 & 22.2 / 23.1\,$\mu$s \\
    10 & \code{aten.sum.dim\_IntList} & L3 & 0.99\% & 0.70\% & $-$0.29 & 333.7M & 98.7\% & 6,008 & 13.8 / 3.25\,$\mu$s \\
    11 & \code{aten.pow.Tensor\_Scalar} & L1 & 0.93\% & 0.51\% & $-$0.42 & 520.5M & 97.7\% & 14,938 & 9.63 / 1.43\,$\mu$s \\
    \tblbot 12 & \code{aten.to.dtype} & L1 & 0.90\% & 1.58\% & $+$0.67 & 2.02B & 92.5\% & 54,823 & 1.54 / 1.28\,$\mu$s \\
    \midrule
    \rowcolor{InfynCardBg}
    \tblboth & \textbf{Top-12 Cumulative Share} & -- & \textbf{94.65\%} & \textbf{93.49\%} & \textbf{$-$1.16} & -- & -- & -- & -- \\
    \bottomrule
  \end{tabularx}
\end{table}

\begin{figure}[htbp]
  \centering \includegraphics[width=\textwidth]{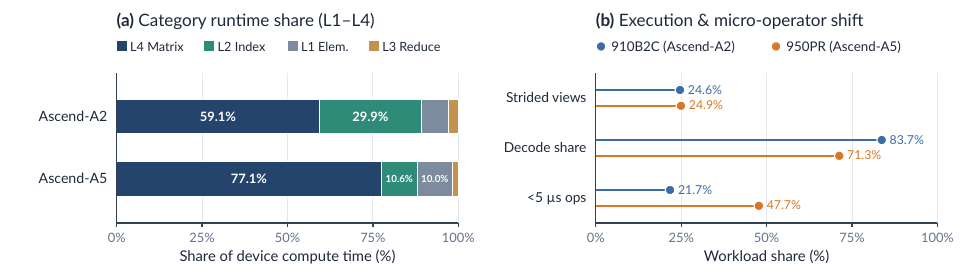}
  \caption{\caplead{Cross-generation shifts in Ascend NPU workloads.}
  (a) Device compute-time breakdown across functional categories L1--L4 on Ascend 910B2C (Ascend-A2) and Ascend 950PR (Ascend-A5).
  (b) Shares of strided cases (24.6\% vs.\ 24.9\%), decode compute time (83.7\% vs.\ 71.3\%), and sub-$5\,\mu$s operators (21.7\% vs.\ 47.7\%).}
  \label{fig:workload_shifts}
\end{figure}

\paragraph{Cross-Generation Bottleneck Migration.}
Compute-time shares for the 42 shared operators have a Spearman rank correlation of $\rho = 0.936$ across generations, yet the total variation distance across all 48 operators reaches $26.40$ percentage points.
Faster indexing and convolution explain much of this shift.
With upgraded scatter-gather hardware and dav-3510 kernels in CANN~9.2.5, median case latency falls from $807\,\mu$s to $74.5\,\mu$s for \code{index.Tensor} and from $286\,\mu$s to $13.1\,\mu$s for \code{conv1d} in \Cref{tab:top12_hotspots}.
In \Cref{fig:workload_shifts}a, the \textbf{L2} share drops from $29.88\%$ to $10.60\%$, while \textbf{L4} rises from $59.09\%$ to $77.09\%$ as \code{linear} and \code{linalg\_solve\_triangular} together dominate 950PR compute time ($42.41\%$ and $25.51\%$, respectively).
Reusing raw source code with hardcoded chip assumptions therefore risks targeting the wrong bottleneck or violating a changed pipeline balance.
Instead, \modelname prioritizes bottlenecks from target profiles and stores scheduling strategies behind explicit hardware guards that search and transfer revalidate on the target (\Cref{sec:method_explore,sec:method_kb}).

\paragraph{Micro-Operator Proliferation and Non-Contiguous Views.}
The share of operators with median baseline latency below $5\,\mu$s more than doubles from $21.7\%$ ($10/46$) on 910B2C to $47.7\%$ ($21/44$) on 950PR in \Cref{fig:workload_shifts}b.
Higher throughput on dav-3510 brings median case latency below this threshold for \code{mul.Tensor} ($11.2 \rightarrow 2.38\,\mu$s), \code{sum.dim\_IntList} ($13.8 \rightarrow 3.25\,\mu$s), and \code{pow.Tensor\_Scalar} ($9.63 \rightarrow 1.43\,\mu$s).
Non-contiguous strided views created above the PyTorch dispatcher account for $24.6\%$ and $24.9\%$ of selected cases on 910B2C and 950PR, respectively.
Among the operators in \Cref{tab:top12_hotspots}, \code{cat} alone spans $3.17 \times 10^5$ distinct runtime shapes on 910B2C.
At sub-$5\,\mu$s latencies, host-wrapper overhead becomes significant and DVFS clock drift biases sequential measurements, so \modelname uses minimal single-launch bindings (\Cref{sec:method_synthesis}) and interleaved profiling (\Cref{sec:method_eval}).

\subsection{{\benchname} Construction and Scoring}
\label{sec:benchmark_spec}

\begin{figure}[htbp]
  \centering \includegraphics[width=\textwidth]{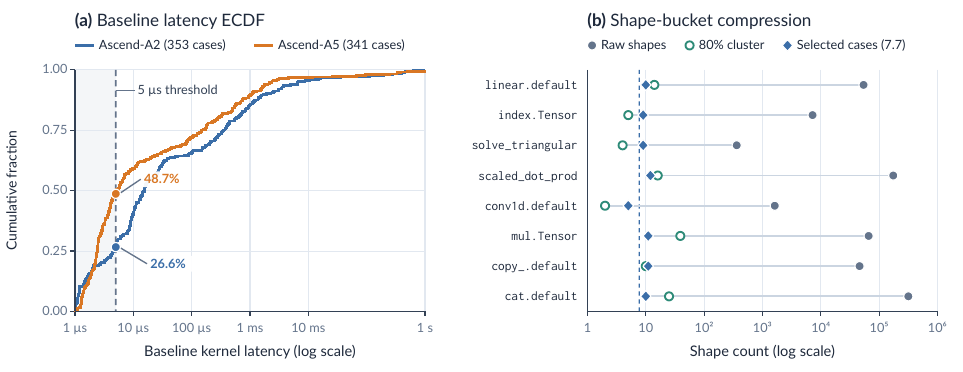}
  \caption{\caplead{Distributions across the 694 cases in \benchname.}
  (a) Empirical CDFs of baseline kernel latency on 910B2C and 950PR relative to the $5\,\mu$s threshold.
  (b) Distinct trace shapes, shape clusters covering 80\% of runtime, and selected cases across 90 operator--generation pairs.}
  \label{fig:benchmark_dist}
\end{figure}

\paragraph{Shape Bucketing and Distribution-Faithful Sampling.}
\benchname preserves production strides and empirical runtime weights, whereas synthetic suites weight contiguous inputs equally~\citep{ouyang2025kernelbench,li2025tritonbench,wen2025multikernelbench}.
To cluster up to $3.2 \times 10^5$ raw shapes per operator in \Cref{fig:benchmark_dist}b, we bucket dynamic dimensions by powers of two.
We preserve small dimensions and architectural constants $\mathcal{D}_{\text{static}}$ (hidden widths, head sizes, and expert counts) by mapping each dimension $d$ to
\begin{equation}
  \phi(d) =
  \begin{cases}
    [d,\, d], & \text{if } d \le 16 \text{ or } d \in \mathcal{D}_{\text{static}}, \\
    \bigl[\,2^{\lceil \log_2 d \rceil - 1} + 1,\; 2^{\lceil \log_2 d \rceil}\,\bigr], & \text{otherwise}.
  \end{cases}
  \label{eq:dim_bucket}
\end{equation}
We supplement the highest-weight prefill and decode buckets with boundary shapes and strided views to obtain 694 cases, or 7.7 per operator per generation.
Each case retains its exact production strides, and we draw inputs from recorded 32-bin value histograms to reproduce heavy-tailed activation magnitudes.

We classify 10 operators on A2 and 21 on A5 as \emph{micro-operators} because their median baseline latency across cases falls below $5.0\,\mu$s.
At the case level, $26.6\%$ of A2 latencies and $48.7\%$ of A5 latencies fall at or below $5\,\mu$s in the empirical CDFs in \Cref{fig:benchmark_dist}a.

\paragraph{Suites, Subsets, and Evaluation Tracks.}
The two generation-matched \textbf{\benchname} suites in \Cref{tab:benchmark_suites} preserve the runtime distributions of their respective platforms.
The 910B2C traces yield 46 operators and 353 cases (87 strided) for \emph{Ascend-A2}, while 950PR traces yield 44 operators and 341 cases (85 strided) for \emph{Ascend-A5}.
To isolate intra-generation scaling, we run the locked \emph{Ascend-A2} suite on 910B2C and Ascend 910C, which pairs Da~Vinci 910 NPU cores with an AArch64 host.
For cross-generation comparisons, \textbf{Core-42} covers the 42 shared hotspots in the 48-operator union ($99.5\%$ of A2 and $99.6\%$ of A5 compute time).
For rapid iteration, \textbf{Lite-16} selects four operators per category L1--L4 ($81.0\%$ of A2 and $66.6\%$ of A5 time).

\begin{table}[htbp]
  \centering
  \caption{\caplead{\benchname suites, hardware mapping, and cross-platform subsets.} $^\dagger$Ascend 910C evaluates the locked Ascend-A2 specification from 910B2C, while Ascend-A5 derives from independent 950PR traces. Subset rows list A2 / A5 counts and compute-time coverage.}
  \label{tab:benchmark_suites}
  \scriptsize\renewcommand{\arraystretch}{1.24}\setlength{\tabcolsep}{3.0pt}
  \begin{tabularx}{\textwidth}{>{\raggedright\arraybackslash}Xlrrrccccc}
    \toprule
    \rowcolor{InfynTblHead}
    \tbltop\textbf{Platform} & \textbf{Microarchitecture} & \textbf{Profiled} & \textbf{Device} & \textbf{Kernel} & \textbf{Compute} & \textbf{Suite} & \textbf{Time} & \textbf{Strided} & \textbf{TVD} \\
    \rowcolor{InfynTblHead}
    \tblbot\textbf{(Suite)} & \textbf{(Host ISA)} & \textbf{Runs} & \textbf{Hours} & \textbf{Calls} & \textbf{Ops (Micro)} & \textbf{Cases} & \textbf{Cov.} & \textbf{Cases} & \textbf{vs.\ A2} \\
    \midrule
    \rowcolor{InfynCardBg}
    \tbltop\textbf{910B2C} (Ascend-A2) & Da~Vinci 910 (x86-64) & 1,864 & 84.05 & 11.76B & 46 (10) & 353 & 99.68\% & 87 (24.6\%) & 0.00 pp \\
    \textbf{910C} (Ascend-A2) & Da~Vinci 910 (AArch64) & --\rlap{$^\dagger$} & --\rlap{$^\dagger$} & --\rlap{$^\dagger$} & 46 (10) & 353 & 99.68\% & 87 (24.6\%) & Locked$^\dagger$ \\
    \tblbot\textbf{950PR} (Ascend-A5) & dav-3510 (x86-64) & 991 & 21.97 & 5.76B & 44 (21) & 341 & 99.58\% & 85 (24.9\%) & 26.40 pp \\
    \midrule
    \tbltop\textbf{Core-42} (A2 / A5) & Shared Operators & -- & -- & -- & 42 (10 / 21) & 321 / 330 & 99.5 / 99.6\% & 84 / 85 & -- \\
    \tblbot\textbf{Lite-16} (A2 / A5) & Balanced Subset & -- & -- & -- & 16 (0 / 5) & 140 / 143 & 81.0 / 66.6\% & 39 / 40 & -- \\
    \bottomrule
  \end{tabularx}
\end{table}

A single timing harness serves \emph{Pure Ascend~C}, \emph{Kernel DSL} (Triton-Ascend, TileLang, PyPTO), and \emph{Open/Hybrid} submissions.
We evaluate \modelname in the \emph{Pure Ascend~C} track, which compiles native Ascend~C kernels with Bisheng without delegating compute to framework or ACL operators.

\paragraph{Verification and Scoring.}
For floating-point outputs, we account for baseline error by requiring each candidate element $\hat{y}_j$ to satisfy
\begin{equation}
  \bigl|\hat{y}_j - y^{\text{ref}}_j\bigr|
  \;\le\; \tau_{\text{abs}} + \tau_{\text{rel}}\,\bigl|y^{\text{ref}}_j\bigr| + \gamma\,\bigl|y^{\text{base}}_j - y^{\text{ref}}_j\bigr|,
  \label{eq:acc_gate}
\end{equation}
where $y^{\text{base}}$ denotes the baseline and $y^{\text{ref}}$ the FP32/FP64 reference.
The tolerance pair $(\tau_{\text{abs}}, \tau_{\text{rel}})$ is $(10^{-2}, 1.6\times 10^{-2})$ for BF16, $(2\times 10^{-3}, 2\times 10^{-3})$ for FP16, $(10^{-5}, 10^{-4})$ for FP32, and $(10^{-10}, 10^{-8})$ for FP64.
The baseline error allowance is $\gamma = 1.5$ for BF16/FP16 and $\gamma = 0$ for FP32/FP64.
Bitwise, layout, cast, and indexing operators require exact equality, and the verifier checks contiguous output strides for \code{contiguous}.
In-place operators must preserve required aliases and leave read-only inputs intact, while unstable \code{sort} must return sorted values and a valid index permutation satisfying $x[\text{idx}] = v$.

We aggregate verified case speedups $s_{k,i} = t^{\text{base}}_{k,i} / t^{\text{cand}}_{k,i}$ with the workload-weighted harmonic mean (\textbf{WHM}),
\begin{equation}
  S_{\text{op}}(k) = \frac{\sum_{i} w_{k,i}}{\sum_{i} w_{k,i} / s_{k,i}}, \qquad S_{\text{suite}} = \frac{\sum_{k} W_k}{\sum_{k} W_k / S_{\text{op}}(k)},
  \label{eq:whm}
\end{equation}
where $w_{k,i}$ is case $i$'s baseline time share within operator $k$ and $W_k$ is operator $k$'s suite compute-time share.
In suite WHM, unverified or slower synthesized kernels fall back to stock CANN ($1.0\times$).
We also report the verification pass rate and fractions of suite operators with verified speedups $>1.0\times$ and $\ge 1.2\times$.
\modelname uses these weights and correctness checks throughout the closed-loop optimization in \Cref{sec:system}.

\section{{\modelname} Design}
\label{sec:system}

\modelname integrates native kernel synthesis, hardware evaluation, guided search, and knowledge transfer in a four-stage closed loop (\Cref{fig:overview}b and \hyperref[alg:search]{Algorithm~1}).
For operator $\mathcal{T}_t$ with weighted cases $\{(x_i,w_i)\}_{i=1}^{m}$, the loop maximizes WHM speedup (\Cref{eq:whm}) subject to the reference contract's numerical accuracy requirements (\Cref{eq:acc_gate}).

On Da~Vinci 910 and dav-3510, each Ascend AI Core executes matrix (\code{Cube}), vector (\code{Vector}), and scalar (\code{Scalar}) instructions on decoupled pipelines.
The \code{MTE2} pipeline loads data from high-bandwidth memory (HBM) into the per-core Unified Buffer (UB), and \code{MTE3} stores results back to HBM.
A schedule can overlap transfers with computation only if all live tiles and temporaries fit within the per-core UB capacity $C_{\text{UB}}$.

Starting from a profile of the stock kernel, \modelname synthesizes multi-path Ascend~C programs $p=(s,\theta)$ with template-free host bindings (\Cref{sec:method_synthesis}).
The schedule $s\in\mathcal{S}$ specifies the operations and their order, while bounded on-device tuning selects tile sizes and buffer depths $\theta\in\Theta(s)$.
A dual-path profiler interleaves baseline and candidate launches, measures compute and asynchronous DMA intervals, and attributes stalls to AI Core pipelines (\Cref{sec:method_eval}).
The search tree uses this evidence and a hypothesis ledger to target paths with the greatest residual cost, while the Controller screens compiled diffs before NPU access (\Cref{sec:method_explore}).
\modelname distills verified schedules and hardware guards into rules that subsequent searches retrieve and revalidate across operators and NPU generations (\Cref{sec:method_kb}).

\begin{tcolorbox}[
  enhanced,
  float=htp,
  colback=white,
  colframe=InfynCardBorder,
  boxrule=0.6pt,
  arc=3pt,
  left=10pt, right=10pt, top=5pt, bottom=5pt,
  width=\textwidth
]
  \phantomsection\label{alg:search}%
  \footnotesize
  \renewcommand{\arraystretch}{1.24}%
  \newcommand{\algno}[1]{\makebox[1.35em][r]{\color{InfynMuted}#1.}\hspace{0.6em}}%
  \begin{tabular}{@{}p{\linewidth}@{}}
    \toprule
    \rowcolor{InfynTblHead}
    \tblboth\textbf{Algorithm 1:} Ascend~C kernel optimization and knowledge distillation in \modelname. \\
    \midrule
    \tbltop\textbf{Input:} Target operator $\mathcal{T}_t$, stock baseline $p_{\text{base}}$, round bounds $(R_{\min},\, R_t)$, knowledge base $\mathcal{W}_t = (\mathcal{R}_t,\, \mathcal{E}_t)$. \\
    \textbf{Output:} Verified kernel $p^{\star}_t$, confirmed speedup $S^{\text{conf}}_t$, updated knowledge base $\mathcal{W}_{t+1}$. \\[3pt]
    \algno{1}$o_0 \leftarrow \algproc{ProfileBaseline}(p_{\text{base}},\, \mathcal{T}_t)$; \quad $\mathcal{T}_{\text{search}} \leftarrow \{(p_{\text{base}},\, 1.0,\, o_0)\}$; \quad $\mathcal{H} \leftarrow \emptyset$ \\
    \algno{2}$s_0 \leftarrow \algproc{PlanShapeDispatch}(\mathcal{T}_t,\, o_0,\, \mathcal{W}_t)$ \hfill {\color{InfynMuted}\textit{// prefill/decode dispatch sketch}} \\[2.5pt]
    \algno{3}\textbf{for} round $r = 1, \dots, R_t$ \textbf{do} \\
    \algno{4}\quad $p_{\text{par}} \leftarrow \algproc{SelectParent}(\mathcal{T}_{\text{search}},\, \mathcal{H})$ \\
    \algno{5}\quad $(h_r,\, s,\, \Theta(s),\, \theta_0) \leftarrow \algproc{GenerateSchedule}(p_{\text{par}},\, o(p_{\text{par}}),\, s_0,\, \mathcal{H},\, \mathcal{W}_t)$ \\
    \algno{6}\quad $s \leftarrow \algproc{CompileWithRepair}(s,\, \theta_0,\, \mathcal{W}_t)$; \quad \textbf{on failure} $\mathcal{H}[h_r] \leftarrow \textit{untested}$; \; \textbf{continue} \\
    \algno{7}\quad \textbf{if} $\neg\,\algproc{ControllerAdmit}(p_{\text{par}},\, o(p_{\text{par}}),\, s,\, \mathcal{T}_t)$ \textbf{then} $\mathcal{H}[h_r] \leftarrow \textit{filtered}$; \; \textbf{continue} \\
    \algno{8}\quad $(\theta^{\star},\, S^{\star},\, o^{\star}) \leftarrow \algproc{VerifyAndAutotune}(s,\, \theta_0,\, \Theta(s),\, \mathcal{T}_t)$; \; \textbf{on failure} $\mathcal{H}[h_r] \leftarrow \textit{untested}$; \; \textbf{continue} \\
    \algno{9}\quad $\mathcal{T}_{\text{search}} \leftarrow \mathcal{T}_{\text{search}} \cup \{((s, \theta^{\star}),\, S^{\star},\, o^{\star})\}$ \\
    \algno{10}\quad $\mathcal{H}[h_r] \leftarrow \textit{supported}$ \textbf{if} $S^{\star} > S(p_{\text{par}})$ \textbf{else} $\textit{refuted}$ \\
    \algno{11}\quad \textbf{if} $r \ge R_{\min}$ \textbf{and} $\algproc{ReachedStoppingCriterion}(\mathcal{T}_{\text{search}})$ \textbf{then break} \\[2.5pt]
    \algno{12}$p^{\star}_t \leftarrow \algproc{BestVerifiedAscendC}(\mathcal{T}_{\text{search}})$; \quad $S^{\text{conf}}_t \leftarrow \operatorname{median}\!\bigl(\algproc{Confirm3x}(p^{\star}_t,\, \mathcal{T}_t)\bigr)$ \\
    \algno{13}$\mathcal{W}_{t+1} \leftarrow \algproc{DistillKnowledge}(\mathcal{W}_t,\, \mathcal{T}_{\text{search}},\, \mathcal{H},\, p^{\star}_t,\, S^{\text{conf}}_t)$; \quad archive full trajectory in $\mathcal{D}_{t+1}$ \\
    \tblbot\algno{14}\textbf{return} $(p^{\star}_t,\, S^{\text{conf}}_t,\, \mathcal{W}_{t+1})$ \\
    \bottomrule
  \end{tabular}
\end{tcolorbox}

\subsection{Parameterized Kernel Generation and On-Device Autotuning}
\label{sec:method_synthesis}

A tile that keeps cores busy during compute-bound prefill can leave many idle on narrow, bandwidth-bound decode inputs (\Cref{sec:workload_char}).
If the LLM fixes tile sizes in the source, an otherwise useful schedule may exceed $C_{\text{UB}}$ or leave too little space for double buffering. \modelname therefore asks the LLM to specify the schedule and its tunable parameters, then selects their values on the NPU.

\paragraph{Shape-Dependent Dispatch and UB Allocation.}
Before synthesis, $\algproc{PlanShapeDispatch}$ combines empirical shape clusters and strides with baseline counters $o_0$ and matching rules from $\mathcal{W}_t$ (\Cref{sec:method_kb}).
The resulting sketch $s_0$ provides up to three branches for prefill, decode, and short launch-dominated inputs.
At runtime, rank, stride contiguity, alignment, and workload thresholds determine which branch executes.
For each branch, the planner checks its largest configuration. If $B_b$ denotes the size in bytes of each simultaneously live queue or temporary $b$, the aligned allocations must satisfy
\[
  \sum_b \left\lceil B_b / A_{\text{UB}} \right\rceil A_{\text{UB}} \le C_{\text{UB}},
  \qquad A_{\text{UB}} = 32~\text{B}.
\]
Double buffering doubles the live footprint of each affected \code{MTE2} or \code{MTE3} queue, so even a small increase in tile size can preclude pipeline overlap.

\paragraph{Template-Free Builds and Bounded On-Device Autotuning.}
For microsecond kernels, a fixed PyTorch C++ wrapper can spend much of the call marshalling arguments and restrict how the host partitions work.
The generator controls minimal host bindings, host-side tiling, multi-file Ascend~C source, and target-specific Bisheng flags. The harness manages ABI flags and binary caching.
Below $30\,\mu$s, the planner requests a single launch with zero workspace and skips tuning. This cutoff is independent of the benchmark's $5\,\mu$s micro-operator threshold.
\modelname tunes only the highest-weight execution path when its latency is $\ge 30\,\mu$s. Its space $\Theta(s)$ contains $2$ to $8$ configurations of at most two compile-time tile or buffer parameters, including the source default $\theta_0$.
Once $(s,\theta_0)$ compiles and passes single-point NPU qualification, host CPUs compile the remaining configurations in parallel. The harness checks accuracy and times each configuration on the NPU (\hyperref[alg:search]{Algorithm~1}, line~8).
To limit sensitivity to timing noise, a challenger $\theta^{\star}$ replaces the default only if its workload-weighted speedup clears a $2\%$ margin, $S(\theta^{\star}) \ge 1.02\,S(\theta_0)$.

\subsection{Interleaved Hardware Profiling and Bottleneck Attribution}
\label{sec:method_eval}

\begin{figure}[htbp]
  \centering
  \includegraphics[width=\textwidth]{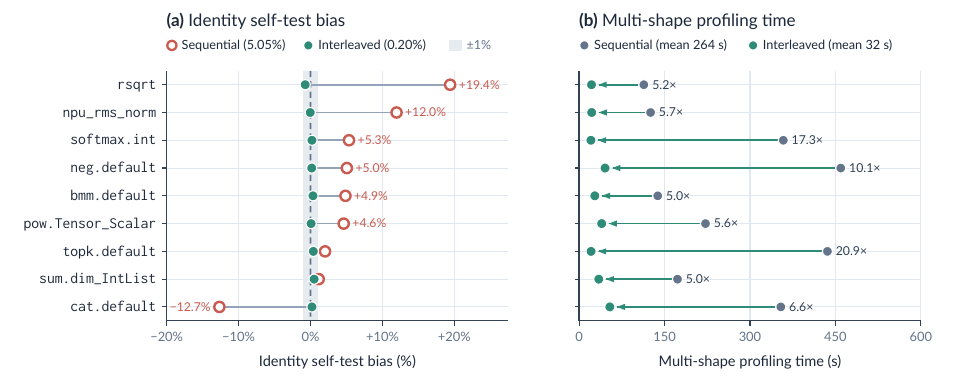}
  \caption{\caplead{Calibration of dual-path interleaved device profiling on Ascend 910B2C.}
  (a) Identity self-test timing error across nine operators ($0.9\,\mu$s to $1.1$~ms case latencies) relative to the $1.000\times$ ground truth, with the $\pm 1\%$ band shaded.
  (b) Multi-shape profiling time per operator under sequential trace collection versus our interleaved profiler (up to $20.9\times$ faster on multi-kernel top-$k$).}
  \label{fig:balanced_timing}
\end{figure}

Sequential timing charges profiler startup and cold device clocks to the first implementation, which biases identity tests by up to $+19.4\%$ below $10\,\mu$s (\Cref{fig:balanced_timing}a).
Even with warm clocks, compute-only timers miss asynchronous System DMA (SDMA) transfers.

\paragraph{Isolated Worker Verification.}
\modelname evaluates each candidate on a dedicated NPU in an isolated worker process.
It confirms execution of the compiled device kernel in profiler traces, checks for delegation to \code{at::*} or \code{aclnn*} operators, and rotates paired input buffers to avoid stale-output reuse~\citep{lange2025robustkbench,woo2025tritonrl}.

\paragraph{Dual-Path Interleaved Timing and DMA Auditing.}
\modelname selects a common timing path for each baseline--candidate pair. For operators with read-only inputs and no DMA or memset on either side, \code{libmspti.so} collects hardware \code{KERNEL} timestamps after warmup. The fast path requires zero dropped records and an activity histogram for each implementation with no H2D, D2H, D2D, or memset DMA calls.
If either side mutates inputs in place, issues internal DMA, or clears memory by DMA memset, both sides require full traces. Examples include \code{copy\_} and \code{zeros\_like}.
MSPTI reports only host enqueue time for memory operations. \modelname instead measures the duration of the union of deduplicated AI Core intervals and \code{task\_time} SDMA and memset intervals, so overlapping work counts once.
Both paths flush L2 with a $384$~MiB read sweep and stabilize device clocks with a $15$~ms DVFS warmup burst before timing.
Randomized \code{ABBA} and \code{BAAB} blocks balance launch order between baseline and candidate. Below $500\,\mu$s, the protocol collects two sets of $50$ runs per side for a total of $100$ per implementation.
Across the nine operators in \Cref{fig:balanced_timing}, median absolute identity-test bias falls from $5.05\%$ to $0.20\%$. This protocol cuts mean multi-shape evaluation time from $264$~s to $32$~s ($8.3\times$).
OS page placement can vary HBM bandwidth across processes by $\pm 5\%$ to $8\%$ on reductions. \modelname therefore confirms the best kernel in three fresh worker processes and reports the median speedup (\hyperref[alg:search]{Algorithm~1}, line~12).

\paragraph{AI Core Pipeline Counters.}
For each verified program $p$, the diagnostic profile $o(p)$ records \code{Cube}, \code{Vector}, \code{Scalar}, \code{MTE2}, and \code{MTE3} utilization alongside the host dispatch share. These measurements tell the search in \Cref{sec:method_explore} whether to change arithmetic, data movement, scalar control, or launch behavior.

\subsection{Controller-Gated Tree Search}
\label{sec:method_explore}

\paragraph{Search Tree and Residual-Cost Targeting.}
Overwriting the current source can discard a working implementation when an edit breaks the build or slows an optimized path.
\modelname retains every verified node $((s,\theta^{\star}),S^{\star},o^{\star})$ in $\mathcal{T}_{\text{search}}$ and balances speedup against visit count when selecting a parent $p_{\text{par}}$.
A case with high baseline weight $w_i$ may already be fast under that parent. \modelname therefore divides each weight by its measured speedup $s_i(p_{\text{par}})$ and normalizes the remaining costs (\Cref{eq:whm}).
\begin{equation}
  c_i(p_{\text{par}}) = \frac{w_i / s_i(p_{\text{par}})}{\sum_{j=1}^{m} w_j / s_j(p_{\text{par}})}.
  \label{eq:residual_cost}
\end{equation}
Each share in \Cref{eq:residual_cost} is also the Amdahl elasticity $c_i(p_{\text{par}}) = \partial \log S_{\text{op}} / \partial \log s_i$ at the parent. A small fractional gain on case $i$ thus yields a fraction $c_i(p_{\text{par}})$ of that gain in operator speedup.
\modelname selects the path $B$ with the largest $\sum_{i\in B} c_i(p_{\text{par}})$ and uses $o(p_{\text{par}})$ to identify its bottleneck. The generator tests a single hypothesis $h_r$ about that stall while preserving paths already at or above $1.0\times$ speedup.
For targeted paths of at least $30\,\mu$s, \modelname evaluates the proposed schedule across $\Theta(s)$ as described in \Cref{sec:method_synthesis}.
After at least $R_{\min}$ rounds, search stops if speedup plateaus over consecutive rounds or the round budget runs out.

\paragraph{Controller Screening.}
Host CPUs can compile and check symbols in parallel, but verification, multi-shape timing, and tile sweeps require exclusive NPU access.
Once an edit or repair compiles, the Controller inspects the source diff against $p_{\text{par}}$ together with the operator specification and $o(p_{\text{par}})$ (\hyperref[alg:search]{Algorithm~1}, line~7).
The Controller skips an edit only when it predicts with high confidence that the kernel will fail runtime verification or fail to beat its parent. Redundant scratchpad copies and per-call stream synchronizations are common reasons to skip an edit.
To keep unfamiliar schedules eligible for measurement, the Controller admits uncertain edits, forces a hardware run after $K_{\max}=2$ consecutive skips, and randomly audits $10\%$ of proposed skips on the NPU.

\paragraph{Hypothesis Ledger.}
\modelname allows up to two repairs for build or tolerance errors and checks the diff and any counter changes $o(p_{\text{par}})\rightarrow o^{\star}$ against $h_r$.
The ledger $\mathcal{H}$ records four outcomes (\hyperref[alg:search]{Algorithm~1}, lines~6--8 and~10). A verified hypothesis is \emph{supported} if $S^{\star}>S(p_{\text{par}})$ and \emph{refuted} if the edit yields no gain at $\theta^{\star}$.
A build or accuracy failure leaves the hypothesis \emph{untested}, while a Controller skip marks it \emph{filtered}. Only a valid hardware comparison can refute a hypothesis, so search can revisit ideas that failed to compile or never reached the NPU.

\subsection{Cross-Operator Knowledge Base}
\label{sec:method_kb}

Operators with different ATen names can share an access pattern and stall on the same pipeline. Raw source couples the schedule to a chip's tile constants, while RL post-training embeds hardware assumptions in a particular generator's weights.
\modelname distills ledger outcomes into $\mathcal{W}_t=(\mathcal{R}_t,\mathcal{E}_t)$, which pairs reusable rules $\mathcal{R}_t$ with verified Ascend~C exemplars $\mathcal{E}_t$. Each rule separates the conditions for reuse from the schedule and its hardware requirements.
\begin{equation}
  u \;=\; \bigl(\,\text{sig},\;\text{diag},\;\text{sched},\;\text{guard}\,\bigr), \qquad u\in\mathcal{R}_t.
  \label{eq:kb_rule}
\end{equation}
For batched triangular systems up to $64\times64$, \Cref{eq:kb_rule} links a small-matrix solve ($\text{sig}$) to scalar stalls and repeated HBM round-trips ($\text{diag}$).
The schedule ($\text{sched}$) keeps tiles in UB, distributes independent solves across AI Cores, and vectorizes column updates. Its guard ($\text{guard}$) requires FP32 inner-product accumulation and $32$~B row-pitch alignment.

Within a generation, planning, synthesis, and repair match the signature by NPU family, access pattern, shape bucket, and dtype, then match the diagnosis to stalls in $o(p)$.
Across generations, \modelname relaxes the family match, rechecks UB capacity and DMA alignment on the target, adjusts the initial tiles, and retunes $\Theta(s)$ on-device when eligible (\Cref{sec:method_synthesis}).
After confirmation, \modelname archives the full trajectory in $\mathcal{D}_{t+1}$ (\hyperref[alg:search]{Algorithm~1}, line~13). It extracts rules from winning schedule diffs and recurring failures and deduplicates them by $(\text{sig},\text{diag})$.
Before promoting $\mathcal{W}_t$ to $\mathcal{W}_{t+1}$, \modelname validates candidate rules on development operators.

\FloatBarrier
\section{Experiments}
\label{sec:experiments}

We describe the evaluation protocol in \Cref{sec:exp_setup} and compare \modelname with stock CANN and CANNBot-CAKE on \benchname in \Cref{sec:exp_main}.
We measure end-to-end PyTorch speedups across five LLM architectures in \Cref{sec:exp_e2e} and isolate the contributions of knowledge transfer and search components in \Cref{sec:exp_ablations}.

\subsection{Implementation Details}
\label{sec:exp_setup}

We run CANN~9.2.5 and PyTorch~2.10.0 on the Ascend 910B2C, 910C, and 950PR platforms in \Cref{tab:benchmark_suites}, with 61, 64, and 128~GiB of HBM, respectively, and report results in the order 910B2C, 910C, and 950PR throughout.

By default, \modelname pairs a GPT-6.3~Astra~\citep{openai2026gpt63astra} generator with the Controller, a frozen Qwen3.8-27B~\citep{qwen2026qwen38} LoRA model trained offline on early search trajectories.
Standard evaluations run five search rounds ($R_t=5$) while holding out the target operator during knowledge base (KB) retrieval.
Head-to-head comparisons with CANNBot-CAKE match both systems at two rounds under GLM-5.3~\citep{zai2026glm5}, and component ablations span eight rounds on a stratified eight-operator suite.
Each operator speedup is the median of three independent confirmation runs over stock CANN.

For end-to-end inference, we evaluate PyTorch models in BF16 at batch size one with a 2,048-token LongBench prompt and 128 greedy decode steps.
We report paired medians over four interleaved ABBA trials and record MSPTI hardware kernel traces for each request.

\subsection{{\benchname} Results}
\label{sec:exp_main}

\begin{figure}[htbp]
  \centering
  \includegraphics[width=\textwidth]{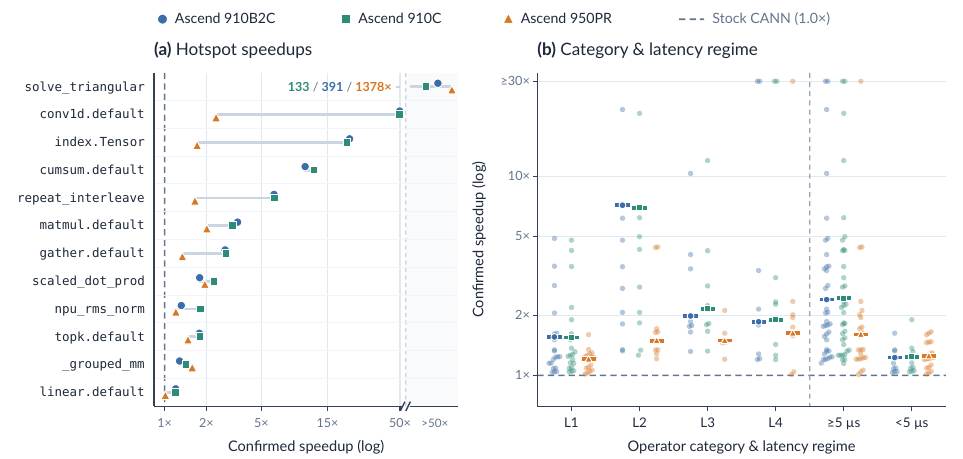}
  \caption{\caplead{Native Ascend~C speedups over stock CANN across 136 \benchname tasks.}
  (a) Confirmed speedups for 12 representative hotspots on Ascend 910B2C, 910C, and 950PR relative to the $1.0\times$ stock baseline (dashed line).
  (b) Per-operator speedups and category WHM across L1--L4 and baseline latency regimes ($\ge 5\,\mu$s vs.\ $<5\,\mu$s).}
  \label{fig:main_results}
\end{figure}

\paragraph{Cross-Platform Performance and Headroom Shift.}
All $136/136$ released \benchname kernels outperform stock CANN, and $113/136$ ($83.1\%$) deliver at least $1.2\times$ speedup.
Suite-wide WHM speedups in \Cref{tab:main_results} reach $2.349\times$ on 910B2C, $2.388\times$ on 910C, and $1.555\times$ on 950PR.
The 42 shared operators in Core-42 follow the same pattern at $2.349\times$, $2.389\times$, and $1.555\times$ WHM.
On 950PR, upgraded scatter-gather units and the dav-3510 kernels in CANN reduce MoE indexing latency, so the share of layout and indexing (L2) falls from $29.88\%$ of baseline compute time on A2 to $10.60\%$.
L2 WHM, the highest on A2, falls from $6.943\times$--$7.152\times$ to $1.493\times$, while matrix operations and solvers (L4) account for $77.09\%$ of 950PR runtime and deliver the largest category speedup ($1.627\times$).
Scratchpad residency and compute scheduling now take priority.
Near the launch floor, single-launch wrappers reduce host marshalling overhead and eliminate workspace allocation, so \modelname accelerates every sub-$5\,\mu$s operator ($10/10$ on each A2 platform and $21/21$ on 950PR).
Across the three platforms in \Cref{fig:main_results}b, these micro-operators reach $1.229\times$--$1.250\times$ WHM versus $1.604\times$--$2.444\times$ for operators at or above $5\,\mu$s.

\begin{table}[htbp]
  \centering
  \caption{\caplead{Native Ascend~C results across all 136 \benchname tasks.} Suite and category speedups report workload-weighted harmonic mean (WHM) under three-process interleaved confirmation. Ascend 910C reuses the locked 910B2C case and operator weights. Total rows split wins and WHM by baseline latency regime at $5\,\mu$s.}
  \label{tab:main_results}
  \scriptsize\renewcommand{\arraystretch}{1.22}\setlength{\tabcolsep}{2.4pt}
  \begin{tabularx}{\textwidth}{lcrccc>{\raggedright\arraybackslash}X}
    \toprule
    \rowcolor{InfynTblHead}
    \tbltop\textbf{Platform /} & \textbf{Pass} & \textbf{Time} & \textbf{Wins} & \textbf{Wins} & \textbf{Suite / Cat.} & \textbf{Representative Speedups} \\
    \rowcolor{InfynTblHead}
    \tblbot\textbf{Operator Category} & \textbf{Rate} & \textbf{Share} & \textbf{($>1\times$)} & \textbf{($\ge 1.2\times$)} & \textbf{WHM} & \textbf{\& Latency Regime Summary} \\
    \midrule
    \multicolumn{7}{l}{\tblboth\textbf{\color{InfynDark}Ascend 910B2C (x86-64, Ascend-A2)}} \\
    \hspace{0.5em}L1: Elementwise \& Casts & 21/21 & 7.94\% & 21/21 & 14/21 & 1.559$\times$ & \code{arange} 4.87$\times$, \code{pow} 3.54$\times$, \code{square} 2.83$\times$ \\
    \hspace{0.5em}L2: Layout \& Indexing & 9/9 & 29.88\% & 9/9 & 9/9 & 7.152$\times$ & \code{index} 21.63$\times$, \code{repeat\_interleave} 6.16$\times$ \\
    \hspace{0.5em}L3: Reduction \& Norm & 8/8 & 2.77\% & 8/8 & 8/8 & 1.988$\times$ & \code{cumsum} 10.33$\times$, \code{argmax} 4.04$\times$, \code{mean} 3.43$\times$ \\
    \hspace{0.5em}L4: Matrix, Conv \& Solvers & 8/8 & 59.09\% & 8/8 & 8/8 & 1.860$\times$ & \code{solve\_tri} 391$\times$, \code{conv1d} 49.7$\times$, SDPA 1.79$\times$ \\
    \rowcolor{InfynCardBg}
    \tblboth\textbf{910B2C Total} & \textbf{46/46} & \textbf{99.68\%} & \textbf{46/46 (100\%)} & \textbf{39/46 (84.8\%)} & \textbf{2.349$\times$} & $\ge$5\,$\mu$s: 36/36 (2.403$\times$); $<$5\,$\mu$s: 10/10 (1.229$\times$) \\
    \midrule
    \multicolumn{7}{l}{\tblboth\textbf{\color{InfynDark}Ascend 910C (AArch64, Ascend-A2)}} \\
    \hspace{0.5em}L1: Elementwise \& Casts & 21/21 & 7.94\% & 21/21 & 14/21 & 1.548$\times$ & \code{arange} 4.78$\times$, \code{pow} 4.24$\times$, \code{square} 3.52$\times$ \\
    \hspace{0.5em}L2: Layout \& Indexing & 9/9 & 29.88\% & 9/9 & 9/9 & 6.943$\times$ & \code{index} 20.70$\times$, \code{repeat\_interleave} 6.19$\times$ \\
    \hspace{0.5em}L3: Reduction \& Norm & 8/8 & 2.77\% & 8/8 & 8/8 & 2.157$\times$ & \code{cumsum} 11.99$\times$, \code{argmax} 4.23$\times$, \code{mean} 2.81$\times$ \\
    \hspace{0.5em}L4: Matrix, Conv \& Solvers & 8/8 & 59.09\% & 8/8 & 8/8 & 1.904$\times$ & \code{solve\_tri} 133$\times$, \code{conv1d} 49.4$\times$, SDPA 2.28$\times$ \\
    \rowcolor{InfynCardBg}
    \tblboth\textbf{910C Total} & \textbf{46/46} & \textbf{99.68\%} & \textbf{46/46 (100\%)} & \textbf{39/46 (84.8\%)} & \textbf{2.388$\times$} & $\ge$5\,$\mu$s: 36/36 (2.444$\times$); $<$5\,$\mu$s: 10/10 (1.241$\times$) \\
    \midrule
    \multicolumn{7}{l}{\tblboth\textbf{\color{InfynDark}Ascend 950PR (x86-64, dav-3510, Ascend-A5)}} \\
    \hspace{0.5em}L1: Elementwise \& Casts & 21/21 & 10.04\% & 21/21 & 14/21 & 1.206$\times$ & \code{neg} 1.60$\times$, \code{masked\_fill} 1.35$\times$, \code{mul} 1.30$\times$ \\
    \hspace{0.5em}L2: Layout \& Indexing & 9/9 & 10.60\% & 9/9 & 9/9 & 1.493$\times$ & \code{isin} 4.42$\times$, \code{scatter} 4.39$\times$, \code{index} 1.72$\times$ \\
    \hspace{0.5em}L3: Reduction \& Norm & 6/6 & 1.85\% & 6/6 & 6/6 & 1.494$\times$ & \code{softmax} 2.12$\times$, \code{mean} 1.63$\times$, \code{topk} 1.47$\times$ \\
    \hspace{0.5em}L4: Matrix, Conv \& Solvers & 8/8 & 77.09\% & 8/8 & 6/8 & 1.627$\times$ & \code{solve\_tri} 1378$\times$, \code{conv1d} 2.35$\times$, SDPA 1.95$\times$ \\
    \rowcolor{InfynCardBg}
    \tblboth\textbf{950PR Total} & \textbf{44/44} & \textbf{99.58\%} & \textbf{44/44 (100\%)} & \textbf{35/44 (79.5\%)} & \textbf{1.555$\times$} & $\ge$5\,$\mu$s: 23/23 (1.604$\times$); $<$5\,$\mu$s: 21/21 (1.250$\times$) \\
    \bottomrule
  \end{tabularx}
\end{table}

\paragraph{Where Schedule Specialization Pays Off.}
The largest gains in \Cref{fig:main_results}a come from schedules that eliminate repeated HBM transfers or replace multiple kernels with one launch.
Keeping batched $64\times 64$ systems in UB throughout the solve cuts median \code{linalg\_solve\_triangular} latency to $0.26$--$1.00$~ms for a $133.3\times$--$1{,}378.0\times$ speedup.
On-chip fusion eliminates intermediate HBM writes for causal padding in depthwise \code{conv1d} (up to $49.7\times$ on A2 and $2.35\times$ on 950PR) and prefix scans in \code{cumsum} ($10.3\times$--$12.0\times$ on A2).
For irregular indexing, double-buffered multi-core DMA overlaps \code{MTE2} loads with \code{MTE3} stores to accelerate \code{index.Tensor} by $20.7\times$--$21.6\times$ on A2 and $1.72\times$ on 950PR.
Phase-specific schedules also accelerate dense kernels.
Pairing Cube prefill tiles with vector decode paths tailored to grouped-query attention (GQA) accelerates \code{scaled\_dot\_product\_attention} by $1.79\times$--$2.28\times$.
Bandwidth-oriented decode tiles yield $1.28\times$--$1.58\times$ on \code{\_grouped\_mm} and accelerate \code{linear} by $1.20\times$ on both A2 platforms.

\paragraph{Comparison with CANNBot-CAKE.}
To isolate system design from generator token efficiency, \Cref{tab:external_comparison} compares \modelname with CANNBot-CAKE~\citep{pan2026cannbotcake} under the same GLM-5.3~\citep{zai2026glm5} generator and a two-round budget on Ascend 910C.
\modelname outperforms CANNBot-CAKE on $32/46$ operators ($69.6\%$), raising verification passes from $33/46$ ($71.7\%$) to $45/46$ ($97.8\%$), wins over stock CANN from $15/46$ ($32.6\%$) to $22/46$ ($47.8\%$), and suite WHM from $1.149\times$ to $1.358\times$.
Cumulative cost per operator drops by $36\%$ in wall time ($4.00$ to $2.55$~h) and by $55\%$ in token usage ($60.0\text{M}$ to $27.0\text{M}$).

Multi-shape device profiling averages 32~s per evaluation, so LLM generation and compile-repair cycles dominate search cost.
Once Round~1 establishes the multi-file Ascend~C build, Round~2 refinement averages $0.99$~h and $7.4\text{M}$ tokens per operator because pipeline counters pinpoint the stalled unit, KB rules narrow candidate schedules, and the Controller screens unpromising diffs before device execution.
Two rounds already recover nearly all of \modelname's five-round GLM-5.3 speedup ($1.358\times$ vs.\ $1.396\times$ WHM, both at $45/46$ passes).

\begin{table}[htbp]
  \centering
  \caption{\caplead{Comparison with CANNBot-CAKE on the Ascend-A2 suite (46 operators).} Both systems run two search rounds with GLM-5.3~\citep{zai2026glm5} on Ascend 910C. Wall time and token counts are per-operator averages per round (two-round cumulative totals in parentheses).}
  \label{tab:external_comparison}
  \scriptsize\renewcommand{\arraystretch}{1.24}\setlength{\tabcolsep}{3.0pt}
  \begin{tabularx}{\textwidth}{>{\raggedright\arraybackslash}Xlcccccc}
    \toprule
    \rowcolor{InfynTblHead}
    \tbltop\textbf{Agent} & \textbf{Generator} & \textbf{Search} & \textbf{Pass} & \textbf{Wins} & \textbf{Suite} & \textbf{Time / Rnd} & \textbf{Tokens / Rnd} \\
    \rowcolor{InfynTblHead}
    \tblbot\textbf{System} & \textbf{Model} & \textbf{Rounds} & \textbf{Rate} & \textbf{($>1\times$)} & \textbf{WHM} & \textbf{(Cumulative)} & \textbf{(Cumulative)} \\
    \midrule
    \tbltop CANNBot-CAKE~\citep{pan2026cannbotcake} & GLM-5.3 & 2 & 33/46 (71.7\%) & 15/46 (32.6\%) & 1.149$\times$ & 2.00~h (4.00~h) & 30.0M (60.0M) \\
    \rowcolor{InfynCardBg}
    \tblboth\textbf{\modelname} & \textbf{GLM-5.3} & \textbf{2} & \textbf{45/46 (97.8\%)} & \textbf{22/46 (47.8\%)} & \textbf{1.358$\times$} & \textbf{1.28~h (2.55~h)} & \textbf{13.5M (27.0M)} \\
    \bottomrule
  \end{tabularx}
\end{table}

\subsection{End-to-End PyTorch Inference}
\label{sec:exp_e2e}

Registering the released kernels through PyTorch's C++ ATen dispatcher accelerates end-to-end inference by $1.305\times$--$4.262\times$ across the 14 model--platform configurations in \Cref{tab:e2e_inference}.
Geometric mean wall-clock speedups reach $2.215\times$ overall and $2.20\times$, $2.05\times$, and $2.46\times$ on 910B2C, 910C, and 950PR, respectively.

\begin{table}[htbp]
  \centering
  \caption{\caplead{End-to-end PyTorch LLM inference acceleration across five model architectures and three Ascend NPUs.} Each configuration runs a 2,048-token prompt and 128 greedy decode steps at batch size one in BF16 ($2\times$ denotes two-card tensor parallelism; all other runs use one card). Latencies and speedups are paired medians over four interleaved ABBA trials (14-configuration geometric mean E2E speedup $2.215\times$).}
  \label{tab:e2e_inference}
  \scriptsize\renewcommand{\arraystretch}{1.22}\setlength{\tabcolsep}{3.4pt}
  \begin{tabularx}{\textwidth}{>{\raggedright\arraybackslash}Xlrrrrr}
    \toprule
    \rowcolor{InfynTblHead}
    \tbltop\textbf{Model} & \textbf{Target} & \textbf{Stock} & \textbf{\modelname} & \textbf{Prefill} & \textbf{Decode} & \textbf{E2E Wall} \\
    \rowcolor{InfynTblHead}
    \tblbot\textbf{(Architecture)} & \textbf{Platform} & \textbf{E2E (s)} & \textbf{E2E (s)} & \textbf{TTFT Spd.} & \textbf{TPOT Spd.} & \textbf{Speedup} \\
    \midrule
    \multicolumn{7}{l}{\tblboth\textit{\textbf{Part A}: Multi-Architecture LLM Inference on Ascend 910B2C (Ascend-A2, x86-64; 5-Model GeoMean 2.20$\times$)}} \\
    Qwen3.8-27B~\citep{qwen2026qwen38} (GDN Dense) & 910B2C & 26.33 & 10.07 & 19.63$\times$ & 1.13$\times$ & \textbf{2.613$\times$} \\
    Qwen3.6-35B-A3B~\citep{qwen2026qwen36} (GDN + MoE) & 2$\times$910B2C & 79.04 & 18.51 & 6.34$\times$ & 4.13$\times$ & \textbf{4.262$\times$} \\
    GLM-4.7-Flash~\citep{zai2026glm47flash} (MLA + MoE) & 910B2C & 16.37 & 10.09 & 1.16$\times$ & 1.63$\times$ & \textbf{1.622$\times$} \\
    Gemma4-26B-A4B~\citep{gemma2026gemma4} (SWA + MoE) & 910B2C & 17.39 & 8.37 & 1.00$\times$ & 2.13$\times$ & \textbf{2.084$\times$} \\
    \tblbot Granite4.2-30B~\citep{ibm2026granite42} (Dense RoPE) & 910B2C & 9.61 & 7.02 & 1.00$\times$ & 1.40$\times$ & \textbf{1.368$\times$} \\
    \midrule
    \multicolumn{7}{l}{\tblboth\textit{\textbf{Part B}: Intra-Generation Multi-Architecture Inference on Ascend 910C (Ascend-A2, AArch64; 5-Model GeoMean 2.05$\times$)}} \\
    Qwen3.8-27B~\citep{qwen2026qwen38} (GDN Dense) & 910C & 27.53 & 13.26 & 17.44$\times$ & 0.99$\times$ & \textbf{2.074$\times$} \\
    Qwen3.6-35B-A3B~\citep{qwen2026qwen36} (GDN + MoE) & 2$\times$910C & 118.99 & 29.33 & 4.36$\times$ & 4.04$\times$ & \textbf{4.055$\times$} \\
    GLM-4.7-Flash~\citep{zai2026glm47flash} (MLA + MoE) & 910C & 22.38 & 13.59 & 1.18$\times$ & 1.66$\times$ & \textbf{1.631$\times$} \\
    Gemma4-26B-A4B~\citep{gemma2026gemma4} (SWA + MoE) & 910C & 23.71 & 11.59 & 1.00$\times$ & 2.08$\times$ & \textbf{2.046$\times$} \\
    \tblbot Granite4.2-30B~\citep{ibm2026granite42} (Dense RoPE) & 910C & 9.56 & 7.32 & 1.00$\times$ & 1.33$\times$ & \textbf{1.305$\times$} \\
    \midrule
    \multicolumn{7}{l}{\tblboth\textit{\textbf{Part C}: Next-Generation GDN \& MoE Inference on Single-Card Ascend 950PR (Ascend-A5, 128 GiB; 4-Model GeoMean 2.46$\times$)}} \\
    Qwen3.8-27B~\citep{qwen2026qwen38} (GDN Dense) & 950PR & 18.52 & 6.41 & 22.06$\times$ & 1.01$\times$ & \textbf{2.888$\times$} \\
    Qwen3.6-35B-A3B~\citep{qwen2026qwen36} (GDN + MoE) & 950PR & 43.79 & 14.07 & 22.10$\times$ & 2.77$\times$ & \textbf{3.117$\times$} \\
    GLM-4.7-Flash~\citep{zai2026glm47flash} (MLA + MoE) & 950PR & 10.32 & 5.85 & 1.22$\times$ & 1.77$\times$ & \textbf{1.746$\times$} \\
    \tblbot Gemma4-26B-A4B~\citep{gemma2026gemma4} (SWA + MoE) & 950PR & 10.93 & 4.72 & 1.19$\times$ & 2.35$\times$ & \textbf{2.313$\times$} \\
    \bottomrule
  \end{tabularx}
\end{table}

\paragraph{Architecture-Specific Bottleneck Relief.}
HBM-bound triangular solves dominate stock GDN prefill.
UB-resident \code{linalg\_solve\_triangular} and fused \code{conv1d} accelerate TTFT by $17.44\times$--$22.10\times$ across the four single-card GDN runs.
On 910B2C, Qwen3.8-27B TTFT falls from $15.88$ to $0.81$~s and full-request latency from $26.33$ to $10.07$~s.
On a single 950PR, Qwen3.6-35B-A3B TTFT falls from $5.46$ to $0.25$~s and full-request latency from $43.79$ to $14.07$~s.
With two-card tensor parallelism, Qwen3.6-35B-A3B achieves TTFT speedups of $6.34\times$ on $2\times$910B2C and $4.36\times$ on $2\times$910C.
For Qwen3.8-27B, decode dominates remaining latency on 2,048-token prompts, with end-to-end speedups of $2.074\times$--$2.888\times$ across platforms.
Extending the prompt to 4,096 tokens increases the baseline prefill share and raises the 910B2C speedup to $3.71\times$.

\begin{figure}[htbp]
  \centering
  \includegraphics[width=\textwidth]{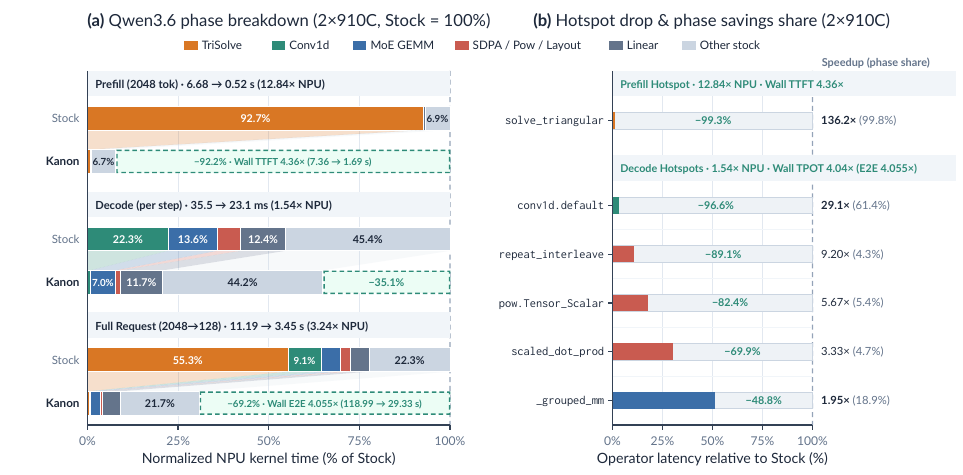}
  \caption{\caplead{Full-pipeline operator breakdown and hotspot latency reductions on Qwen3.6-35B-A3B ($2\times$Ascend 910C).}
  (a) MSPTI NPU kernel-time composition normalized to Stock ($100\%$) across prefill ($2{,}048$ tokens), per-step decode, and the full $2{,}048\rightarrow 128$ request; dashed bands annotate the corresponding wall-clock TTFT and E2E speedups from \Cref{tab:e2e_inference}.
  (b) Per-operator NPU kernel latency relative to each hotspot's stock baseline ($100\%$), alongside in-model speedups and shares of phase kernel-time savings.}
  \label{fig:e2e_operator_breakdown}
\end{figure}

Faster kernels and the elimination of host synchronization during MoE decode improve Qwen3.6-35B-A3B TPOT by $2.77\times$--$4.13\times$ across the three platforms.
Full-request latency falls from $79.04$ to $18.51$~s ($4.262\times$) on $2\times$910B2C, from $118.99$ to $29.33$~s ($4.055\times$) on $2\times$910C, and from $43.79$ to $14.07$~s ($3.117\times$) on a single 950PR.
Activating all 11 qualified Ascend~C operators on $2\times$910C in \Cref{fig:e2e_operator_breakdown}a cuts prefill, per-step decode, and full-request NPU kernel time by $92.2\%$ ($12.84\times$), $35.1\%$ ($1.54\times$), and $69.2\%$ ($3.24\times$), respectively ($4.055\times$ end-to-end wall speedup).
During prefill in \Cref{fig:e2e_operator_breakdown}b, UB-resident \code{linalg\_solve\_triangular} runs $136.2\times$ faster ($-99.3\%$) and delivers $99.8\%$ of the phase savings.
During decode, five distinct operators drive the kernel-time reduction: fused \code{conv1d} ($29.1\times$, $-96.6\%$, $61.4\%$ of decode savings), asynchronous \code{\_grouped\_mm} ($1.95\times$, $-48.8\%$, $18.9\%$), \code{pow.Tensor\_Scalar} ($5.67\times$, $-82.4\%$, $5.4\%$), \code{scaled\_dot\_product\_attention} ($3.33\times$, $-69.9\%$, $4.7\%$), and \code{repeat\_interleave} ($9.20\times$, $-89.1\%$, $4.3\%$).
Consuming device-resident expert offsets directly inside \code{\_grouped\_mm} also eliminates the thousands of host-blocking stream synchronizations per request incurred when stock composite execution copies offsets to the host, raising wall-clock decode TPOT speedup to $4.04\times$--$4.13\times$ on A2.
GLM-4.7-Flash and Gemma4-26B-A4B similarly reach $1.622\times$--$1.746\times$ and $2.046\times$--$2.313\times$ end to end, respectively.

On dense Granite4.2-30B, decode-specialized \code{linear} and \code{scaled\_dot\_product\_attention} reduce request latency from $9.61$ to $7.02$~s ($1.368\times$) on 910B2C and from $9.56$ to $7.32$~s ($1.305\times$) on 910C.

\paragraph{Dispatch Overhead and Numerical Fidelity.}
Precompiled C++ boxed ATen guards execute in under a microsecond and route shapes outside calibrated bounds to stock CANN.
In Guard-Only trials with custom kernel execution disabled, dispatch changes median request wall time by $+0.01\%$ and median MSPTI device kernel time by $-0.03\%$.
All 14 configurations produce finite logits with first-step FP32 logit cosine similarity of $0.999$--$1.000$ and 128-step teacher-forced top-1 agreement of $95.3\%$--$100\%$ relative to stock inference.
On 950PR, GLM-4.7-Flash and Gemma4-26B-A4B each match stock greedy token IDs at all $128/128$ steps.

\subsection{Ablation Studies}
\label{sec:exp_ablations}

\paragraph{Knowledge Accumulation and Cross-Chip Transfer.}
As shown in \Cref{tab:knowledge_transfer}, the distilled 910B KB raises Round~1 passes on 910B2C from $37/46$ to $45/46$ and increases Round~1 WHM by $51.1\%$ from $1.124\times$ to $1.698\times$.
By Round~5, guided search raises WHM by $10.5\%$ from $1.942\times$ to $2.145\times$ and passes all $46/46$ operators.
Direct reuse of the 910B KB on 910C yields $45/46$ passes and $1.652\times$ WHM in Round~1, reaching $2.185\times$ WHM in Round~5.

\begin{table}[htbp]
  \centering
  \caption{\caplead{Five-round knowledge base accumulation and cross-chip transfer across Ascend platforms.} R1 and R5 report verification pass rates and suite WHM after one and five search rounds under target-operator retrieval holdout. Percentage gains are relative to the matched five-round cold-start baseline on the same platform.}
  \label{tab:knowledge_transfer}
  \scriptsize\renewcommand{\arraystretch}{1.24}\setlength{\tabcolsep}{2.8pt}
  \begin{tabularx}{\textwidth}{>{\raggedright\arraybackslash}Xlccccc}
    \toprule
    \rowcolor{InfynTblHead}
    \tbltop\textbf{Target Platform} & \textbf{Mounted} & \textbf{R1} & \textbf{R5} & \textbf{R1} & \textbf{R5} & \textbf{WHM Gain vs.} \\
    \rowcolor{InfynTblHead}
    \tblbot\textbf{\& Setting} & \textbf{Knowledge Base} & \textbf{Pass} & \textbf{Pass} & \textbf{WHM} & \textbf{WHM} & \textbf{Cold Start (R1 / R5)} \\
    \midrule
    \multicolumn{7}{l}{\tblboth\textit{\textbf{Stage 1 \& 2}: Within-Chip Knowledge Accumulation on Ascend 910B2C (Ascend-A2, 46 Operators)}} \\
    Ascend 910B2C (Cold Start) & w/o Knowledge Base & 37/46 (80.4\%) & 45/46 (97.8\%) & 1.124$\times$ & 1.942$\times$ & Ref \\
    \rowcolor{InfynCardBg}
    \tblboth\textbf{Ascend 910B2C (KB-Guided)} & \textbf{+ 910B KB} & \textbf{45/46 (97.8\%)} & \textbf{46/46 (100\%)} & \textbf{1.698$\times$} & \textbf{2.145$\times$} & \textbf{+51.1\% / +10.5\%} \\
    \midrule
    \multicolumn{7}{l}{\tblboth\textit{\textbf{Stage 3}: Intra-Architecture Cross-Chip Reuse on Ascend 910C (Ascend-A2, AArch64, 46 Operators)}} \\
    \rowcolor{InfynCardBg}
    \tblboth\textbf{Ascend 910C (Direct Reuse)} & \textbf{+ 910B KB} & \textbf{45/46 (97.8\%)} & \textbf{46/46 (100\%)} & \textbf{1.652$\times$} & \textbf{2.185$\times$} & -- \\
    \midrule
    \multicolumn{7}{l}{\tblboth\textit{\textbf{Stage 4}: Cross-Architecture Transfer to Ascend 950PR (dav-3510, Ascend-A5, 44 Operators)}} \\
    Ascend 950PR (Cold Start) & w/o Knowledge Base & 34/44 (77.3\%) & 42/44 (95.5\%) & 1.042$\times$ & 1.246$\times$ & Ref \\
    Ascend 950PR (Cross-Arch) & + 910B KB (Retuned) & 41/44 (93.2\%) & 44/44 (100\%) & 1.218$\times$ & 1.448$\times$ & +16.9\% / +16.2\% \\
    \rowcolor{InfynCardBg}
    \tblboth\textbf{Ascend 950PR (Full A2 KB)} & \textbf{+ \{910B, 910C\} KB (Retuned)} & \textbf{42/44 (95.5\%)} & \textbf{44/44 (100\%)} & \textbf{1.264$\times$} & \textbf{1.498$\times$} & \textbf{+21.3\% / +20.2\%} \\
    \bottomrule
  \end{tabularx}
\end{table}

Cross-architecture transfer with on-device retuning raises Round~5 passes on 950PR from $42/44$ to $44/44$ with either KB.
The 910B KB raises Round~5 WHM from $1.246\times$ to $1.448\times$ ($+16.2\%$), and the combined $\{\mathrm{910B},\mathrm{910C}\}$ KB reaches $1.498\times$ ($+20.2\%$).
Continued KB distillation on each target produces the released libraries in \Cref{tab:main_results}, with WHMs of $2.349\times$, $2.388\times$, and $1.555\times$.
Hardware guards let \modelname transfer scratchpad residency and double-buffered DMA schedules across chips while adapting tile sizes and vector instructions on device.

\paragraph{Synthesis, Guided Search, and Controller Screening.}
The full system in \Cref{tab:component_ablations} reaches $1.842\times$ WHM after eight rounds on eight stratified 910B2C operators that account for $65.2\%$ of A2 compute time.
All variants pass $8/8$ operators, so differences reflect schedule quality and search cost.
Removing AI Core pipeline counters causes the largest WHM loss ($19.1\%$, to $1.490\times$) because scalar latency cannot distinguish \code{MTE2} memory stalls from \code{Vector} saturation, two bottlenecks that require different edits.
Replacing the hypothesis ledger with an unstructured scratchpad makes search revisit unsuccessful edits, which reduces WHM by $13.0\%$ and increases wall time by $12.7\%$.
Replacing tree backtracking with in-place overwrites costs $5.2\%$ WHM.
Removing counters, tree backtracking, and the ledger together reduces WHM by $14.2\%$ and increases wall time by $19.6\%$.
The joint ablation loses less WHM than removing counters alone because a tree without stall attribution can repeatedly branch from suboptimal parents.

\begin{table}[htbp]
  \centering
  \caption{\caplead{Component ablations on eight stratified \benchname hotspots on Ascend 910B2C.} Two operators per category L1--L4 (\textit{pow.Tensor\_Scalar}, \textit{silu}, \textit{embedding}, \textit{index.Tensor}, \textit{sum.dim\_IntList}, \textit{npu\_rms\_norm}, \textit{conv1d}, and \textit{linear}) cover $65.2\%$ of A2 compute time over eight search rounds; all variants pass $8/8$ operators. Percentage changes are relative to the full-system reference, and NPU evaluations and wall time in minutes are per-operator averages.}
  \label{tab:component_ablations}
  \scriptsize\renewcommand{\arraystretch}{1.22}\setlength{\tabcolsep}{3.0pt}
  \begin{tabularx}{\textwidth}{>{\raggedright\arraybackslash}Xlcccc}
    \toprule
    \rowcolor{InfynTblHead}
    \tbltop\textbf{Ablated Variant} & \textbf{Modified} & \textbf{Suite} & \textbf{$\Delta$} & \textbf{NPU} & \textbf{Wall} \\
    \rowcolor{InfynTblHead}
    \tblbot\textbf{(8-Op Suite, 910B2C)} & \textbf{Mechanism} & \textbf{WHM} & \textbf{WHM} & \textbf{Evals} & \textbf{Time} \\
    \midrule
    \rowcolor{InfynCardBg}
    \tblboth\textbf{\modelname (Full System)} & \textbf{Full Synthesis, Search \& Gate} & \textbf{1.842$\times$} & \textbf{Ref} & \textbf{14.3} & \textbf{71.4m} \\
    \midrule
    \multicolumn{6}{l}{\tblboth\textit{\textbf{Synthesis \& Parameter Tuning} (\Cref{sec:method_synthesis})}} \\
    w/o Native Ascend~C & Triton-Ascend~\citep{tillet2019triton} DSL Routing & 1.577$\times$ & -14.4\% & 15.8 & 81.3m \\
    w/o Tile Autotuning & Source Default $\theta_0$ Only & 1.665$\times$ & -9.6\% & 8.0 & 58.6m \\
    \tblbot w/o Template-Free Binding & Fixed PyTorch~\citep{ansel2024pytorch2} C++ Wrapper & 1.706$\times$ & -7.4\% & 14.0 & 68.1m \\
    \midrule
    \multicolumn{6}{l}{\tblboth\textit{\textbf{Hardware-Guided Tree Search} (\Cref{sec:method_eval,sec:method_explore})}} \\
    w/o Pipeline Counters & Scalar Latency Feedback Only & 1.490$\times$ & -19.1\% & 14.1 & 69.6m \\
    w/o Hypothesis Ledger & Unstructured Scratchpad & 1.603$\times$ & -13.0\% & 15.9 & 80.5m \\
    w/o Search Tree & Linear In-Place Overwrite & 1.746$\times$ & -5.2\% & 13.6 & 66.3m \\
    \tblbot Unstructured Agent Loop & w/o Counters, Tree \& Ledger & 1.580$\times$ & -14.2\% & 16.4 & 85.4m \\
    \midrule
    \multicolumn{6}{l}{\tblboth\textit{\textbf{Controller Screening} (\Cref{sec:method_explore})}} \\
    \tblbot w/o Controller Gate & Evaluate All Compiled Edits & 1.829$\times$ & -0.7\% & 18.8 (+31.5\%) & 81.8m (+14.6\%) \\
    \bottomrule
  \end{tabularx}
\end{table}

Native Ascend~C gives \modelname control over irregular DMA, and restricting synthesis to Triton-Ascend costs $14.4\%$ WHM.
Fixing tile sizes at the source default $\theta_0$ disables on-device autotuning and costs $9.6\%$ WHM.
A fixed PyTorch C++ wrapper forfeits the marshalling savings of minimal bindings on short calls and costs $7.4\%$ WHM.
The Controller reduces NPU use by screening compiled edits before device execution.
Removing it lowers WHM by $0.7\%$ to $1.829\times$, increases NPU evaluations per operator by $31.5\%$ from $14.3$ to $18.8$, and raises wall time by $14.6\%$.

\FloatBarrier
\section{Related Work}
\label{sec:related}

\Cref{tab:related_comparison} compares \modelname with tensor compilers, tile DSLs, and LLM kernel optimizers.

\begin{table}[htbp]
  \centering
  \caption{\caplead{Comparison with tensor compilers, tile DSLs, and LLM kernel optimizers.} Symbols mark full support ($\checkmark$), partial or offline support ($\circ$), and unsupported features (--). Tags identify target hardware, code representation, knowledge or weight store, profiler, and pre-hardware gate. A host-side cost model or learned predictor screens candidates before profiling.}
  \label{tab:related_comparison}
  \scriptsize\renewcommand{\arraystretch}{1.16}\setlength{\tabcolsep}{2.5pt}
  \begin{tabularx}{\textwidth}{Ycccccc}
    \toprule
    \rowcolor{InfynTblHead}
    \tbltop\textbf{System /} & \textbf{Multi-Gen} & \textbf{Native} & \textbf{Decoupled} & \textbf{Knowledge} & \textbf{Interleaved} & \textbf{Pre-NPU} \\
    \rowcolor{InfynTblHead}
    \tblbot\textbf{Line of Work} & \textbf{NPU} & \textbf{Kernel C++} & \textbf{Autotune} & \textbf{Base} & \textbf{HW Eval.} & \textbf{Gate} \\
    \midrule
    \tbltop TVM~\citep{chen2018tvm}, Ansor~\citep{zheng2020ansor}, MetaSchedule~\citep{shao2022metaschedule} & $\circ$ & -- (IR) & $\checkmark$ & -- & $\circ$ & $\checkmark$ (cost) \\[1.8pt]
    Unity~\citep{unger2022unity}, Mirage~\citep{wu2025mirage} & -- & -- (IR) & $\circ$ & -- & $\checkmark$ & $\circ$ \\[1.8pt]
    Triton~\citep{tillet2019triton}, TileLang~\citep{wang2025tilelang} & $\circ$ & -- (DSL) & $\circ$ & -- & -- & -- \\[1.8pt]
    AlphaEvolve~\citep{novikov2025alphaevolve} & $\circ$ (TPU) & $\circ$ & -- & $\circ$ (pop.) & $\checkmark$ & -- \\[1.8pt]
    AI CUDA Eng.~\citep{lange2025aicuda}, EvoEngineer~\citep{guo2025evoengineer}, CAKE~\citep{ye2026cake} & -- & $\circ$ & $\circ$ & -- & $\circ$ & $\circ$ \\[1.8pt]
    Kevin~\citep{baronio2025kevin}, CUDA-L1~\citep{li2025cudal1}, Dr.~Kernel~\citep{liu2026drkernel}, CUDA~Agent~\citep{dai2026cudaagent} & -- & $\circ$ & -- & -- (RL) & $\checkmark$ & -- \\[1.8pt]
    SwizzlePerf~\citep{tschand2025swizzleperf} & -- & $\circ$ & -- & -- & $\circ$ (PMU) & -- \\[1.8pt]
    KernelEvolve~\citep{liao2025kernelevolve} & $\checkmark$ (MTIA) & $\circ$ & $\circ$ & $\checkmark$ & $\circ$ & -- \\[1.8pt]
    CANNBot-CAKE~\citep{pan2026cannbotcake}, AgenticCANN~\citep{qiu2026agenticcann} & $\circ$ (1-Gen) & $\circ$ & $\circ$ & $\checkmark$ & $\circ$ & -- \\[1.8pt]
    AscendKernelGen~\citep{cao2026ascendkernelgen}, AscendLLM~\citep{wang2026ascendllm} & $\circ$ (1-Gen) & $\circ$ & -- & $\circ$ (RL/skill) & $\circ$ & -- \\[2.2pt]
    \rowcolor{InfynCardBg}
    \tblboth\textbf{\modelname (Ours)} & \textbf{$\checkmark$ (A2--A5)} & \textbf{$\checkmark$ (Ascend~C)} & \textbf{$\checkmark$ (On-Device)} & \textbf{$\checkmark$ ($\mathcal{W}_t$)} & \textbf{$\checkmark$ (MSPTI+DMA)} & \textbf{$\checkmark$ (Ctrl.)} \\
    \bottomrule
  \end{tabularx}
\end{table}

\paragraph{LLM Program Search and Kernel Agents.}
Combining language models or RL policies with hardware verifiers has produced strong results in matrix multiplication, sorting, compiler pass ordering, and algorithm search~\citep{fawzi2022alphatensor,mankowitz2023alphadev,romeraparedes2024funsearch,cummins2024llmcompiler,novikov2025alphaevolve,yu2026kernelsurvey}.
GPU agents refine CUDA or Triton code through evolutionary or multi-agent search~\citep{lange2025aicuda,chen2025cudallm,wang2025geak,wei2025astra,guo2025evoengineer,zhu2025qimeng}, post-train generators with multi-turn RL on measured speedups~\citep{li2025autotriton,baronio2025kevin,li2025cudal1,woo2025tritonrl,liu2026drkernel,dai2026cudaagent}, use PMU counters in prompts~\citep{tschand2025swizzleperf}, or specialize inference engines for individual models~\citep{qin2026enginetailor}.
CAKE~\citep{ye2026cake} uses compiler feedback to rank and filter candidates before hardware evaluation. On MTIA, KernelEvolve~\citep{liao2025kernelevolve} retrieves optimization knowledge indexed by bottleneck.
On Ascend NPUs, AscendKernelGen~\citep{cao2026ascendkernelgen} and AscendLLM~\citep{wang2026ascendllm} post-train Ascend~C generators with SFT and RL. AscendLLM also maintains reusable skill memory.
AgenticCANN~\citep{qiu2026agenticcann} and CANNBot-CAKE~\citep{pan2026cannbotcake} guide evolutionary search with hierarchical domain taxonomies and collaborative knowledge books.
\modelname combines parameterized Ascend~C generation and on-device tile sweeps with the Controller screening source diffs before interleaved MSPTI/SDMA profiling. It transfers schedule rules across NPU generations by rechecking hardware guards and retuning tile sizes on the target.

\paragraph{Tensor Compilers and Superoptimizers.}
Halide~\citep{ragankelley2013halide} separated algorithm definitions from schedules, an approach extended to cost-model auto-schedulers in TVM, AutoTVM, Tensor Comprehensions, FlexTensor, Ansor, and MetaSchedule~\citep{chen2018tvm,chen2018autotvm,vasilache2018tc,zheng2020flextensor,zheng2020ansor,shao2022metaschedule}.
Later compilers added multi-level tensorized IRs~\citep{lattner2021mlir,zheng2022amos,feng2023tensorir,ding2023hidet,hagedorn2023graphene}, tile and wave memory schedulers~\citep{ma2020rammer,zhu2022roller,zheng2022astitch,shi2023welder}, dynamic-shape codegen~\citep{zhu2021disc,zheng2022dietcode}, Python bytecode capture in PyTorch~2~\citep{ansel2024pytorch2}, and algebraic superoptimizers~\citep{jia2019taso,wang2021pet,unger2022unity,zheng2023einnet,wu2025mirage}.
\modelname adopts Ansor's split between high-level program sketches and parameter tuning and AutoTVM's host-side candidate filtering, but generates native Ascend~C directly so irregular gathers, short convolutions, and scratchpad-resident triangular solves are not restricted to dense tensor-algebra IRs or lagging NPU DSL backends.

\paragraph{Kernel Libraries, DSLs, and Benchmarks.}
Vendor and hand-written libraries~\citep{chetlur2014cudnn,liao2021ascend,xing2022bolt,zhai2023bytetransformer,dao2022flashattention,dao2024flashattention2,shah2024flashattention3,ye2025flashinfer} and tile DSLs such as Triton~\citep{tillet2019triton}, ThunderKittens~\citep{spector2024thunderkittens}, and TileLang~\citep{wang2025tilelang} provide heavily tuned reference implementations for dense operators.
Early LLM kernel suites~\citep{ouyang2025kernelbench,li2025tritonbench,wen2025multikernelbench,saroufim2025backendbench} spurred synthesis work, and later audits exposed timing and reward-hacking loopholes~\citep{lange2025robustkbench,woo2025tritonrl}.
Recent trace-grounded and hardware-anchored benchmarks, including FlashInfer-Bench~\citep{xing2026flashinferbench}, FastKernels~\citep{oliaro2026fastkernels}, Atrex-Bench~\citep{yang2026atrex}, NPUKernelBench~\citep{cao2026ascendkernelgen}, CANNBench~\citep{gao2026cannbench}, AscendGYM~\citep{zhang2026ascendgym}, and KernelRank~\citep{si2026kernelrank}, evaluate realistic shapes and multi-accelerator optimization budgets~\citep{williams2009roofline,reddi2020mlperf}.
\benchname complements these suites by pairing multi-model empirical runtime weights with strided views across matched Ascend-A2 and Ascend-A5 specifications under interleaved compute and DMA timing.

\paragraph{LLM Runtimes and Model Architectures.}
LLM serving engines combine continuous batching, paged KV caches, chunked prefill, and disaggregated prefill/decode~\citep{yu2022orca,aminabadi2022deepspeed,kwon2023vllm,sheng2023flexgen,gale2023megablocks,agrawal2024sarathi,patel2024splitwise,zhong2024distserve,zheng2024sglang}.
Recent models combine MoE~\citep{fedus2022switch,jiang2024mixtral,deepseek2024v3,deepseek2025r1}, MLA caches~\citep{deepseek2024v2}, and linear or state-space recurrences~\citep{peng2023rwkv,sun2023retnet,gu2023mamba,yang2024gla,dao2024mamba2,lieber2024jamba,yang2025gateddeltanet}.
\modelname targets the indexing, convolution, and solver operators that become bottlenecks when running these models on new non-CUDA hardware.
\FloatBarrier
\section{Conclusion and Future Directions}
\label{sec:limitations}

\paragraph{Conclusion.}
\modelname transfers schedules across operators and NPU generations by recording the access pattern and pipeline stall behind each optimization, rechecking hardware constraints, and retuning tiles on the target.
All 136 \benchname kernels outperform stock CANN, with WHM speedups of $2.35\times$, $2.39\times$, and $1.56\times$ on Ascend 910B2C, 910C, and 950PR, respectively.
Scratchpad-resident triangular solves and fused causal convolutions reduce GDN prefill TTFT by up to $22.1\times$.
On Qwen3.6-35B-A3B, keeping expert offsets on device eliminates thousands of host-blocking stream synchronizations per request and contributes to $2.77\times$--$4.13\times$ decode TPOT speedups ($3.12\times$--$4.26\times$ end-to-end).
Integrated into PyTorch, these kernels accelerate end-to-end LLM inference across 14 model--platform configurations by up to $4.26\times$, with a $2.22\times$ geometric mean speedup.
We release \benchname and all 136 verified Ascend~C kernels.

\paragraph{Future Directions.}
\begin{itemize}
  \item \textbf{Cross-operator subgraph fusion.} On dav-3510, $47.7\%$ of benchmark operators have median latency below $5\,\mu$s. We plan to fuse adjacent operations in normalization, rotary embeddings, KV-cache writes, and recurrent GDN updates to reduce launches and keep intermediates on chip. Interleaved profiling under graph capture will measure the effect on complete requests.
  \item \textbf{Joint compute--communication scheduling.} We plan to combine AI Core counters with cross-rank timing to schedule local computation alongside \code{AllReduce}, \code{AllToAll}, and \code{ReduceScatter}. The search will coordinate when each rank produces, transfers, and consumes a tile to overlap communication with useful work on the request's critical path.
  \item \textbf{Closed-loop post-training across NPUs and GPUs.} We plan to post-train compact kernel generators and Controllers on hardware-verified trajectories $\mathcal{D}_{t+1}$ that link source edits to numerical accuracy, pipeline utilization, and latency. Subsequent hardware measurements will update both the training data and the scheduling rules, allowing generators to reuse common access patterns while learning each target's resource constraints.
\end{itemize}

\section*{Contributors}

Hanfu Han, Jiahao Yang, Jie Xu, Ruitian Shi, and Zihao Zhang.

{\footnotesize\color{InfynMuted}\textit{Listed alphabetically by first name.}}

\bibliographystyle{plainnat}
\bibliography{references}

\end{document}